\documentclass[10pt,a4paper,logo]{paper}
\usepackage[authoryear,round]{natbib}
\usepackage{mathtools,multirow,float,algorithm,algpseudocode,tcolorbox}
\definecolor{title_blue}{HTML}{204899}
\definecolor{cite_blue}{HTML}{044DC1}
\definecolor{cite_purple}{HTML}{7406A7}
\hypersetup{pdftitle={Vivid Memories: Fine-Grained Trajectory Memory for On-Policy Agent Self-Distillation},pdfauthor={Seongyun Lee and Minju Seo},colorlinks=true,linkcolor=cite_purple,citecolor=cite_blue,urlcolor=cite_purple}
\newcommand{\methodname}{\textsc{VIVID}}
\newcommand{\lprog}{\textsc{prog}}
\newcommand{\lrec}{\textsc{rec}}
\newcommand{\lerr}{\textsc{err}}
\newcommand{\lneut}{\textsc{neut}}
\newcommand{\lred}{\textsc{red}}
\newcommand{\Progress}{\textsc{progress}}
\newcommand{\Recovery}{\textsc{recovery}}
\newcommand{\CriticalError}{\textsc{critical\_error}}
\newcommand{\Neutral}{\textsc{neutral}}
\newcommand{\Redundant}{\textsc{redundant}}
\newcommand{\ahat}{\hat{A}}
\newcommand{\sgn}{\operatorname{sign}}

\title{Vivid Memories: Fine-Grained Trajectory Memory for On-Policy Agent Self-Distillation}
\newcommand{\vividtitle}{Vivid Memories: Fine-Grained Trajectory Memory\\for On-Policy Agent Self-Distillation}
\author[1]{Seongyun Lee}
\author[2]{Minju Seo}
\affil[1]{KAIST AI}
\affil[2]{LG AI Research}
\correspondingauthor{Contact: \email{seongyun@kaist.ac.kr}}
\reportnumber{}
\begin{abstract}
An agent can make a mistake and repair it in the same rollout, yet a shared rollout advantage gives both actions identical credit. Compressing the rollout into a skill can also obscure the circumstances that distinguish the two decisions. We introduce \methodname{}, which preserves the agent's own trajectories and uses individual turns twice during training. Before acting, the agent retrieves examples from successful and failed attempts in similar states. After each rollout, an offline judge labels the turns to scale their group-relative advantages without reversing their signs. At evaluation, the trained policy acts without retrieval or a judge. On AppWorld, ALFWorld, and Sokoban, \methodname{} outperforms Skill-SD by 7.5 to 7.9 percentage points in mean pass@1 across three backbones. Replacing half of the successful precedents with examples from failed attempts raises mean pass@1 on Qwen3-4B from 66.7\% to 72.0\%.
\end{abstract}

\begin{document}
\maketitle\par\vspace{2pt}
\noindent\textbf{Project page}\quad\url{https://sylee0520.github.io/vivid-memories/}
\hfill\textcolor{title_blue}{\textbf{ICLR 2027}}

\section{Introduction}
\label{sec:introduction}

An agent finds a birthday on April 15 and needs to schedule a reminder one week earlier. It enters April 9, catches the error, and moves the reminder to April 8. Which actions should it repeat next time? In this AppWorld example the agent earns a final reward of 0.5 (Appendix~\ref{app:case_recovery}). That score alone cannot distinguish the correct lookup, the date error, and the repair.

Agent memory systems often turn experience into reusable skills or reflections \citep{wang2023voyager,shinn2023reflexion,zhao2024expel,wang2024awm}. Skill-SD uses these compact records to condition a teacher during self-distillation \citep{wang2026skillsd}. Compression can obscure the precise action and observation that distinguish a mistake from a recovery. Standard group relative policy optimization (GRPO) also loses this distinction when it applies the same advantage to every action in a rollout \citep{shao2024deepseekmath}.

We ask whether an agent can learn more from its own experience by preserving the state, action, and feedback at each turn. Failed attempts are a useful test because an agent may need the first several steps of a failed solution to solve a new task. Even a rejected tool call can reveal which argument to change when a similar state recurs.

\begin{figure}[t]
\centering
\includegraphics[width=\linewidth]{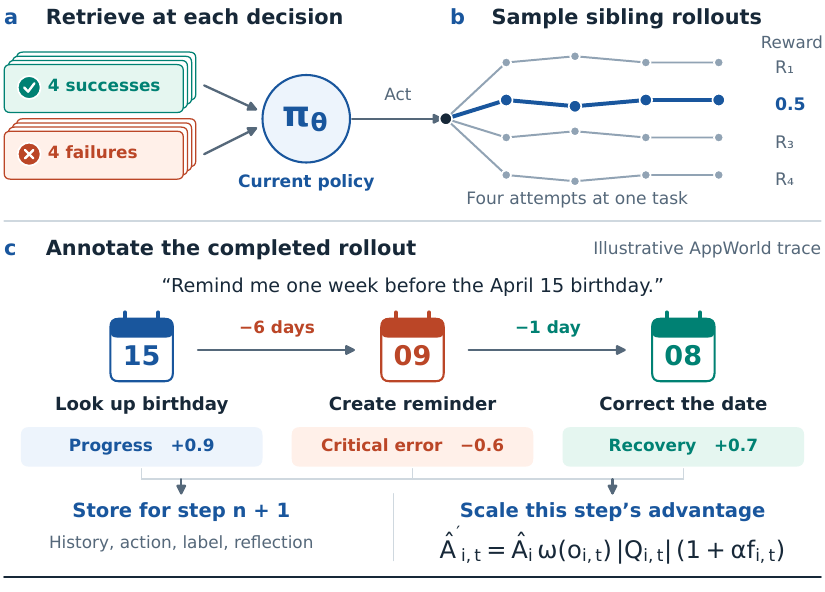}
\caption{\textbf{How \methodname{} learns from a repair.} (a) A state query retrieves four turns from each outcome pool when available. (b) Four rollouts of the same task yield a group-relative advantage for each attempt. (c) In the highlighted attempt, the API accepts an incorrect date. An offline judge labels the error and its repair separately. The numbers beside the labels are judge scores $Q$, distinct from the environment reward of 0.5. Each turn contributes to the current update and becomes available for retrieval at the next step. The deployed policy uses neither memory nor a judge.}
\label{fig:framework}
\end{figure}

\methodname{} uses each annotated turn in two ways (Figure~\ref{fig:framework}). During collection, the agent retrieves examples from successful and failed trajectories whose histories resemble its current state. After collection, an offline judge identifies progress, errors, and repairs in the new rollout. The labels scale each turn's advantage by a nonnegative weight, while environment rewards determine which rollouts score above their group mean.

Although an error can still receive positive credit in an above-average rollout, letting the judge reverse the sign lowers pass@1 on all three benchmarks (Section~\ref{sec:sign_analysis}).

With the store and judge removed at evaluation, \methodname{} improves pass@1 over Skill-SD on all nine backbone--benchmark pairs. On Qwen3-4B, combining both training signals yields 72.0\% mean pass@1, compared with 68.8\% for retrieval alone and 67.5\% for weighting alone.

\section{Related Work}
\label{sec:related_work}

\paragraph{Memory for language agents.}
Generative Agents, MemoryBank, and MemGPT store summaries, observations, or records for later retrieval \citep{park2023generativeagents,zhong2024memorybank,packer2023memgpt}; Memp, Voyager, and Agent Workflow Memory compress experience into procedures, executable skills, or workflows \citep{fang2025memp,wang2023voyager,wang2024awm}; Reflexion and ExpeL distill failures into verbal reflections or insights \citep{shinn2023reflexion,zhao2024expel}. These are inference-time memories consumed by prompting, and compression is what makes them fit. \methodname{} targets training-time memory: raw trajectories with step-level annotations, including failures, and a trained policy that carries no memory at deployment.

\paragraph{On-policy agent training and credit assignment.}
GRPO and DAPO use group-relative feedback \citep{shao2024deepseekmath,yu2025dapo}. In multi-turn settings, ArCHer learns a critic \citep{zhou2024archer}, RAGEN studies training stability \citep{wang2025ragen}, and GiGPO compares actions at shared anchor states within a batch \citep{feng2025gigpo}. On-policy distillation trains on the student's own samples \citep{agarwal2024gkd}, whose diversity can improve learning \citep{zhang2026ssd}. Skill-SD supplies compact skills to a teacher \citep{wang2026skillsd}. In \methodname{}, the policy consults its own earlier decisions directly. We use self-distillation to describe this transfer from memory-assisted rollouts to a standalone policy. The optimization objective is a weighted GRPO surrogate.

\paragraph{LLM feedback and process supervision.}
Model feedback can supervise preferences \citep{bai2022constitutional,lee2024rlaif}, evaluate responses \citep{zheng2023judging}, or score intermediate reasoning steps \citep{lightman2024verify,wang2024mathshepherd}. Here the judge sees the consequences of actions in an interactive environment. Its annotations affect both the current update and the examples available to future rollouts.

\Needspace{7\baselineskip}\section{Method}
\label{sec:method}

\subsection{Problem Setup}
\label{sec:method_setup}

\methodname{} stores trajectories uncompressed and annotates each turn with step-level outcome information; the memory conditions rollouts and shapes advantages, both at training time. We consider a multi-turn task $x$ with horizon $H$. A rollout $\tau_i=(u_{i,0},\ldots,u_{i,T_i-1})$ consists of turns, each containing the agent's thought, executable action, and the environment observation returned after the action. The policy $\pi_\theta$ generates action tokens autoregressively from the task prompt and interaction history, and a completed rollout receives a verified scalar reward $R_i=R(x,\tau_i)\in[0,1]$ (in AppWorld, the fraction of task-specific unit tests passed). For each task we sample $G$ rollouts and compute the group-relative advantage of GRPO \citep{shao2024deepseekmath},
\begin{equation}
\ahat_i=\frac{R_i-\frac{1}{G}\sum_{j=1}^{G}R_j}{\mathrm{std}(R_1,\ldots,R_G)+\epsilon},
\label{eq:grpo_advantage}
\end{equation}
which is initially shared by all action tokens of $\tau_i$; \methodname{} converts it into a turn-specific shaped advantage.

\subsection{Uncompressed Trajectory Memory}
\label{sec:memory}

\methodname{} maintains a memory store $\mathcal{M}$ whose items are complete trajectories with turn annotations,
\begin{equation}
m=\big(x,\tau,R,\mathrm{outcome}_{\mathrm{final}},\{\xi_t\}_{t=0}^{T-1}\big),
\qquad
\xi_t=\big(h_t,e_t,o_t,Q_t,\rho_t,f_t,\mathcal{A}^{\mathrm{alt}}_t\big),
\end{equation}
where $h_t$ is the pre-action history, $e_t$ its embedding, $o_t$ a categorical outcome label, $Q_t\in[-1,1]$ a continuous turn value, $\rho_t$ a short diagnostic reflection, $f_t$ a fork score, and $\mathcal{A}^{\mathrm{alt}}_t$ the set of distinct sibling actions at the same turn index. Storing the original sequence lets the retriever show the exact arguments and environment response for each action.

\paragraph{Indexing and update order.}
We render the interaction history before turn $t$ as text and encode it with frozen \texttt{all-MiniLM-L6-v2} \citep{wang2020minilm}. We normalize the 384-dimensional vector to unit length, so inner-product search in FAISS ranks candidates by cosine similarity \citep{douze2024faiss,johnson2019billion}. At the start of step $n$, we move the pending buffer $\mathcal{P}$ into $\mathcal{M}$. The index stays fixed during collection. New trajectories enter $\mathcal{P}$ only after annotation, so siblings from the same step cannot retrieve one another \citep{wang2026skillsd}.

\subsection{Offline Turn Annotation}
\label{sec:judge}

After a rollout completes, an LLM judge annotates each turn given the task prompt, the full trajectory, the final reward, and the terminal outcome, emitting $(o_t,Q_t,\rho_t)$ with
\begin{equation}
o_t\in\mathcal{O}=\{\lprog,\lneut,\lrec,\lerr,\lred\},
\label{eq:outcome_set}
\end{equation}
where, throughout the paper, $\lprog=\Progress$, $\lrec=\Recovery$, $\lerr=\CriticalError$, $\lneut=\Neutral$, and $\lred=\Redundant$. $Q_t$ is defined so that positive values indicate useful actions, negative values harmful actions, and values near zero neutral or uncertain turns (prompt in Appendix~\ref{app:prompts}). The judge is intentionally \emph{offline}: it sees the future trajectory and final reward when labeling earlier turns, which provides hindsight credit assignment (a locally reasonable turn that later leads to a dead end should receive a low value); it never generates actions and is used only at training time. We treat hindsight as an explicit, ablated design axis: Section~\ref{sec:supervision_sources} reports a \emph{causal} judge that sees only the prefix up to the labeled turn.

\paragraph{Fork score.}
\methodname{} also computes a programmatic fork score from sibling rollouts: for each task and turn index, the normalized entropy of the empirical distribution of \emph{distinct} sibling actions across the $G$ rollouts,
\begin{equation}
f_t=H\big(\{a_{i,t}\}_{i=1}^{G}\big)/\log G\in[0,1].
\label{eq:fork_score}
\end{equation}
We group calls by tool name and canonical argument structure, including keys and value types or identifiers. Formatting and argument order do not distinguish actions. For example, if four siblings split evenly between two actions, $f_t=\log 2/\log 4=0.5$. Four different actions give $f_t=1$, and four identical actions give $f_t=0$. A high $f_t$ indicates diverse choices \citep{zhang2026ssd}. Because we align siblings by turn index, those choices may come from different states.

\subsection{Balanced Turn-Level Retrieval}
\label{sec:retrieval}

At the start of each turn we embed the current history and query the index. We seek four precedents from successful trajectories and four from failed or partial attempts. The quota refers to the final trajectory outcome. A turn drawn from a failed trajectory can itself represent progress. Within the candidate set we use maximal marginal relevance \citep{carbonell1998mmr} to trade off similarity to the query against redundancy with the selected turns $\mathcal{S}$,
\begin{equation}
\mathrm{MMR}(c)=\lambda_{\mathrm{M}}\,\mathrm{sim}(c,e_t)-(1-\lambda_{\mathrm{M}})\max_{c'\in\mathcal{S}}\mathrm{sim}(c,c').
\label{eq:mmr}
\end{equation}
We set $\lambda_{\mathrm M}=0.7$ and take at most two turns from a given source task. Each example includes local history, the action, the label, a reflection, and available sibling alternatives. The prompt identifies the failure pool as examples to avoid (Appendix~\ref{app:prompts}). We refresh the block at each turn and save the exact sampling prompt for the policy update.

\paragraph{A retrieved contrast.}
Consider an agent scheduling a recurring meeting after looking up Alex. Two precedents have nearly identical cosine similarity to this state (0.78 and 0.76). One uses the contact identifier returned by a lookup. The other passes the name directly and fails. A second failure records an invalid frequency argument. At the same checkpoint, greedy decoding without the block supplies \texttt{Alex} and \texttt{every\_week}. With the block it supplies \texttt{c\_47} and \texttt{weekly}, and the call succeeds (Appendix~\ref{app:case_before_after}). This example isolates how the prompt can change training data collection. We measure the learned policy separately without precedents.

\subsection{Reward-Consistent Turn-Level Advantage Shaping}
\label{sec:loss}

The central training signal is a turn-specific weight that shapes the GRPO advantage. For trajectory $i$ and turn $t$,
\begin{equation}
w_{i,t}=\omega(o_{i,t})\,|Q_{i,t}|\,(1+\alpha f_{i,t}),
\qquad
\ahat'_{i,t}=\ahat_i\,w_{i,t},
\label{eq:turn_weight}
\end{equation}
where $|Q_{i,t}|$ (clipped to $[0,1]$) acts as a confidence gate, $\alpha=0.2$, and
\begin{equation}
\omega(\lprog)=1.0,\quad \omega(\lerr)=1.5,\quad \omega(\lrec)=1.3,\quad \omega(\lneut)=0.5,\quad \omega(\lred)=0.3,
\label{eq:outcome_weights}
\end{equation}
so that $w_{i,t}\in[0,1.8]$. These values were fixed a priori and never tuned on an evaluation split (Appendix~\ref{app:hyperparams} gives a post-hoc sensitivity analysis); Equation~\eqref{eq:turn_weight} is the single definition of the weight used throughout the paper and the code. We optimize the clipped surrogate \citep{schulman2017ppo}
\begin{equation}
\mathcal{L}_{\mathrm{VIVID}}(\theta)=-\frac{1}{N}\sum_{i,k}\min\!\Big(r_{i,k}\,\ahat'_{i,t(k)},\;\mathrm{clip}(r_{i,k},1-\epsilon_l,1+\epsilon_h)\,\ahat'_{i,t(k)}\Big),
\label{eq:vivid_loss}
\end{equation}
where $r_{i,k}=\pi_\theta(y_{i,k}\mid x,y_{i,<k})/\mathrm{sg}[\pi_{\theta_{\mathrm{old}}}(y_{i,k}\mid x,y_{i,<k})]$ is the token importance ratio, $k$ indexes action tokens, $t(k)$ maps a token to its turn, $N$ is the number of action tokens, and $\epsilon_l=0.2$, $\epsilon_h=0.28$ follow the Clip-Higher motivation of DAPO \citep{yu2025dapo}. Here $x,y_{i,<k}$ denotes the complete sampling context, including the precedents for the current turn.

\paragraph{What the weight preserves.}
Since $0\leq w_{i,t}\leq1.8$, we have $\ahat_i\ahat'_{i,t}=w_{i,t}\ahat_i^2\geq0$. Positive weights preserve the sign, and zero weights remove the corresponding policy term. If all siblings earn equal rewards, every shaped advantage is zero. This guarantee applies to the advantage in the surrogate. It does not guarantee that every action in a successful trajectory was useful. In particular, a recovery in a below-average rollout can still receive negative credit. A learned value baseline could provide a different turn-level signal \citep{schulman2016gae}. Section~\ref{sec:sign_analysis} tests the simpler alternative of using the sign of $Q$.

\paragraph{Training loop and evaluation protocol.}\label{sec:protocol}
Algorithm~\ref{alg:vivid} gives the full update. At evaluation, we remove the precedent block and decode greedily from the task and interaction history. No method queries an external store or judge during evaluation.

\section{Experiments}
\label{sec:experiments}

\subsection{Experimental Setup}
\label{sec:exp_setup}

\paragraph{Benchmarks and models.}
We evaluate on AppWorld \citep{trivedi2024appworld} (multi-step operations over structured app states through APIs), ALFWorld \citep{shridhar2021alfworld} (text-based embodied instruction following), and Sokoban \citep{SchraderSokoban2018} (long-horizon planning with irreversible moves); splits and curricula follow Skill-SD (Appendix~\ref{app:implementation}). Backbones are Qwen3-1.7B, Qwen3-4B \citep{yang2025qwen3}, and Llama-3.1-8B \citep{grattafiori2024llama}; Qwen3-4B is the main backbone for analyses and the main ablations are replicated on Llama-3.1-8B.

\paragraph{Baselines and protocol parity.}
We compare the instruction-tuned backbone before agent training with four training procedures. Vanilla OPD uses on-policy distillation \citep{agarwal2024gkd}. Vanilla GRPO uses the rollout advantage unchanged. Skill-Aug GRPO conditions rollouts on retrieved skills. Skill-SD uses an external teacher to extract skills \citep{wang2026skillsd}. We re-implemented Skill-SD and reran it alongside the other baselines. Trained methods share the backbone, LoRA configuration, splits, four rollouts per task, and 200 optimization steps (Table~\ref{tab:protocol}). We examine external supervision costs separately in Section~\ref{sec:supervision_sources}.

\paragraph{Metrics and uncertainty.}
Accuracy (Acc) is pass@1, the fraction of tasks solved in one attempt. Completion (Comp) gives partial credit for progress. We report both on a 0--100 scale and average the three benchmarks equally. Results average at least three seeds. The reported seed standard deviation is approximately one pass@1 point across configurations. We interpret small differences descriptively because this summary does not establish the uncertainty of individual contrasts.

\subsection{Main Results}
\label{sec:main_results}

\begin{table}[!t]
\centering
\tiny
\setlength{\tabcolsep}{4.2pt}
\renewcommand{\arraystretch}{1.12}
\resizebox{\linewidth}{!}{%
\begin{tabular}{llcccccccc}
\toprule
\multirow{2}{*}{Backbone} & \multirow{2}{*}{Method}
& \multicolumn{2}{c}{AppWorld} & \multicolumn{2}{c}{ALFWorld} & \multicolumn{2}{c}{Sokoban} & \multicolumn{2}{c}{Average} \\
\cmidrule(lr){3-4}\cmidrule(lr){5-6}\cmidrule(lr){7-8}\cmidrule(lr){9-10}
& & Acc & Comp & Acc & Comp & Acc & Comp & Acc & Comp \\
\midrule
\multirow{6}{*}{Qwen3-1.7B}
& Base Model       & 5.5 & 28.0 & 6.0 & 25.0 & 8.0 & 22.0 & 6.5 & 25.0 \\
& Vanilla OPD      & 16.0 & 45.0 & 18.0 & 38.0 & 14.0 & 28.0 & 16.0 & 37.0 \\
& Vanilla GRPO     & 36.0 & 62.0 & 38.0 & 60.0 & 38.0 & 58.0 & 37.3 & 60.0 \\
& Skill-Aug GRPO   & 28.0 & 60.0 & 25.0 & 50.0 & 12.0 & 25.0 & 21.7 & 45.0 \\
& Skill-SD         & 50.0 & 72.0 & 50.0 & 70.0 & 47.0 & 62.0 & 49.0 & 68.0 \\
& \textbf{\methodname{} (ours)} & \textbf{58.0} & \textbf{77.0} & \textbf{57.0} & \textbf{75.0} & \textbf{54.5} & \textbf{67.5} & \textbf{56.5} & \textbf{73.2} \\
\midrule
\multirow{6}{*}{Qwen3-4B}
& Base Model       & 8.8 & 39.1 & 10.0 & 35.0 & 12.5 & 32.0 & 10.4 & 35.4 \\
& Vanilla OPD      & 22.8 & 59.7 & 25.0 & 50.0 & 21.9 & 37.5 & 23.2 & 49.1 \\
& Vanilla GRPO     & 50.9 & 76.3 & 55.0 & 75.0 & 51.6 & 68.8 & 52.5 & 73.4 \\
& Skill-Aug GRPO   & 42.1 & 76.1 & 40.0 & 65.0 & 20.3 & 37.5 & 34.1 & 59.5 \\
& Skill-SD         & 64.9 & 84.9 & 65.0 & 82.0 & 62.5 & 71.1 & 64.1 & 79.3 \\
& \textbf{\methodname{} (ours)} & \textbf{74.0} & \textbf{90.0} & \textbf{72.0} & \textbf{87.0} & \textbf{70.0} & \textbf{77.0} & \textbf{72.0} & \textbf{84.7} \\
\midrule
\multirow{6}{*}{Llama-3.1-8B}
& Base Model       & 12.0 & 42.0 & 12.0 & 36.0 & 14.0 & 33.0 & 12.7 & 37.0 \\
& Vanilla OPD      & 28.0 & 60.0 & 28.0 & 50.0 & 24.0 & 38.0 & 26.7 & 49.3 \\
& Vanilla GRPO     & 55.0 & 78.0 & 58.0 & 76.0 & 54.0 & 70.0 & 55.7 & 74.7 \\
& Skill-Aug GRPO   & 45.0 & 72.0 & 42.0 & 65.0 & 22.0 & 38.0 & 36.3 & 58.3 \\
& Skill-SD         & 68.0 & 85.0 & 68.0 & 83.0 & 65.0 & 73.0 & 67.0 & 80.3 \\
& \textbf{\methodname{} (ours)} & \textbf{76.0} & \textbf{91.0} & \textbf{75.0} & \textbf{88.0} & \textbf{73.0} & \textbf{79.0} & \textbf{74.7} & \textbf{86.0} \\
\bottomrule
\end{tabular}}
\caption{\textbf{Retrieval-free evaluation.} Acc measures pass@1 and Comp measures completion. Bold entries mark the highest mean for each backbone. All trained policies use the same rollout budget.}
\label{tab:main_results_multi_model}
\end{table}

\methodname{} improves both metrics on all nine backbone--benchmark pairs (Table~\ref{tab:main_results_multi_model}). Relative to Skill-SD, the mean pass@1 gains are 7.5 points on Qwen3-1.7B, 7.9 on Qwen3-4B, and 7.7 on Llama-3.1-8B. The corresponding completion gains are 5.2, 5.4, and 5.7 points. On Qwen3-4B the largest pass@1 gain is on AppWorld, where the score rises from 64.9 to 74.0. Appendix~\ref{app:scaling} breaks down the results by backbone.

\begin{figure}[t]
\centering
\includegraphics[width=\linewidth]{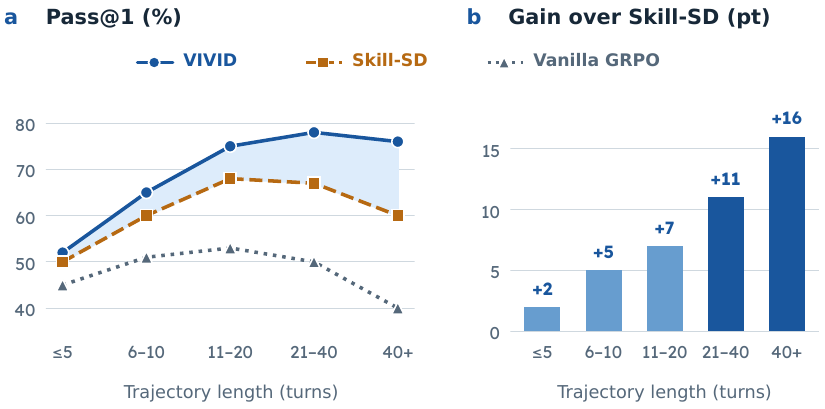}
\caption{\textbf{The performance gap widens on longer trajectories.} (a) Pass@1 on Qwen3-4B, with shading between \methodname{} and Skill-SD. (b) The vertical gap in percentage points. Values are approximate readings of the length analysis in Figure~\ref{fig:appendix_length_analysis}, with the original bin labels.}
\label{fig:evidence}
\end{figure}

\paragraph{Where is the gap largest?}
The advantage over Skill-SD rises from about two points for trajectories of at most five turns to about sixteen in the longest bin (Figure~\ref{fig:evidence}b). The difference reflects two trends. Skill-SD drops from about 68\% in the 11--20 bin to 60\% in the longest bin, while \methodname{} remains near 75\%. Length is an observed property of a rollout, so this comparison cannot isolate the effect of horizon from task difficulty or policy behavior.

\paragraph{Does the policy rely on repeated tasks?}
Removing task repetition lowers performance for all three methods in Figure~\ref{fig:appendix_scaling_transfer}. Even with zero repetition, \methodname{} reaches approximately 60\% pass@1, compared with 45\% for Skill-SD and 30\% for Vanilla GRPO. The ordering also holds on the out-of-domain split. Similar states can recur across distinct tasks, so these tests leave open how well retrieval works when the new states themselves are unfamiliar.

\section{Analyses}
\label{sec:analyses}

\subsection{How Many Failed Examples Should the Agent Retrieve?}
\label{sec:failure_memory_analysis}
All analyses use Qwen3-4B unless stated otherwise, under the protocol and uncertainty conventions of Section~\ref{sec:exp_setup}.

\begin{table}[!t]
\centering
\small
\setlength{\tabcolsep}{4.5pt}
\renewcommand{\arraystretch}{1.12}
\setlength{\tabcolsep}{4pt}
\begin{minipage}[t]{0.56\linewidth}
\centering
\resizebox{\linewidth}{!}{%
\begin{tabular}{lcccc}
\toprule
Retrieval pool & AppWorld & ALFWorld & Sokoban & Avg \\
\midrule
Top-$K$ (no balance) & 66.0 & 64.0 & 61.0 & 63.7 \\
Failure-only          & 67.0 & 65.0 & 62.0 & 64.7 \\
Success-only          & 69.0 & 67.0 & 64.0 & 66.7 \\
\textbf{Balanced 50/50 (\methodname{})} & \textbf{74.0} & \textbf{72.0} & \textbf{70.0} & \textbf{72.0} \\
\bottomrule
\end{tabular}}
\end{minipage}\hfill
\begin{minipage}[t]{0.40\linewidth}
\centering
\begin{tabular}{ccccc}
\toprule
\multicolumn{5}{c}{Success/failure quota (Avg pass@1)} \\
\cmidrule(lr){1-5}
0/100 & 25/75 & \textbf{50/50} & 75/25 & 100/0 \\
64.7 & 68.0 & \textbf{72.0} & 71.0 & 66.7 \\
\bottomrule
\end{tabular}
\end{minipage}
\caption{\textbf{Retrieval composition on Qwen3-4B.} The left panel reports pass@1 by benchmark. The right varies the success/failure quota while holding $K=8$, the diversity penalty, and the per-task cap fixed.}
\label{tab:failure_memory}
\end{table}

Replacing four of eight successful precedents with turns from failed attempts raises mean pass@1 from 66.7 to 72.0 (Table~\ref{tab:failure_memory}). The gain is largest on Sokoban, at six points. Failed turns alone reach 64.7, slightly above unconstrained Top-$K$ at 63.7. The quota sweep also shows an asymmetry. Six successes and two failures score 71.0, just one point below the best observed split. Reversing that mix gives 68.0. These results support retaining both pools, with limited evidence for preferring exactly four successes over six.

\subsection{Component Ablation and Cross-Backbone Replication}
\label{sec:component_ablation}

\begin{table}[!t]
\centering
\small
\setlength{\tabcolsep}{4pt}
\renewcommand{\arraystretch}{1.12}
\resizebox{\linewidth}{!}{%
\begin{tabular}{lccc@{\hskip 10pt}cc}
\toprule
& \multicolumn{3}{c}{Qwen3-4B} & \multicolumn{2}{c}{Llama-3.1-8B} \\
\cmidrule(lr){2-4}\cmidrule(lr){5-6}
Variant & Avg Acc & Avg Comp & $\Delta$Acc & Avg Acc & $\Delta$Acc \\
\midrule
\methodname{} (full) & \textbf{72.0} & \textbf{84.7} & -- & \textbf{74.7} & -- \\
\quad w/o failed memory (success-only storage)  & 66.7 & 80.5 & $-$5.3 & 69.7 & $-$5.0 \\
\quad w/o raw trajectory (compressed summaries)  & 65.0 & 79.5 & $-$7.0 & 68.2 & $-$6.5 \\
\quad w/o step labels (trajectory-level outcome only)  & 65.5 & 79.8 & $-$6.5 & 68.8 & $-$5.9 \\
\quad w/o balanced retrieval & 65.3 & 79.6 & $-$6.7 & -- & -- \\
\quad w/o retrieval (weighting only) & 67.5 & 81.5 & $-$4.5 & -- & -- \\
\quad w/o weighting (retrieval only) & 68.8 & 82.6 & $-$3.2 & -- & -- \\
\quad w/o $|Q|$ confidence gate & 69.5 & 83.0 & $-$2.5 & -- & -- \\
\quad w/o fork bonus & 70.8 & 84.0 & $-$1.2 & -- & -- \\
\midrule
\textit{ref:} Skill-SD (re-run) & 64.1 & 79.3 & $-$7.9 & 67.0 & $-$7.7 \\
\bottomrule
\end{tabular}}
\caption{\textbf{Component ablations.} $\Delta$Acc is the change in mean pass@1 relative to the full method on the same backbone. Dashes indicate the reference row or an unreported comparison.}
\label{tab:ablation_components}
\end{table}

Replacing raw trajectories with summaries produces the largest drop among the three changes tested on both backbones (Table~\ref{tab:ablation_components}). The loss is 7.0 points on Qwen3-4B and 6.5 on Llama-3.1-8B. Removing turn labels costs 6.5 and 5.9 points, respectively. Success-only storage costs 5.3 and 5.0. On Qwen3-4B, removing the fork bonus changes pass@1 by just 1.2 points. Each row changes one part of the full method, so the differences need not add up.

\subsection{What Does the Judge Contribute?}
\label{sec:supervision_sources}

\begin{table}[!t]
\centering
\small
\setlength{\tabcolsep}{3.5pt}
\renewcommand{\arraystretch}{1.12}
\resizebox{\linewidth}{!}{%
\begin{tabular}{clcccc}
\toprule
& Configuration & AppWorld & ALFWorld & Sokoban & Avg \\
\midrule
\multirow{4}{*}{(A)}
& \methodname{} full: tags displayed $+$ gradient weighting & \textbf{74.0} & \textbf{72.0} & \textbf{70.0} & \textbf{72.0} \\
& Retrieval-only: tags displayed, no weighting & -- & -- & -- & 68.8 \\
& Weighting-only: gradient weighting, no retrieval & -- & -- & -- & 67.5 \\
& Judge-free retrieval: no tags, no weighting, balance on $R$ (no LLM) & 64.5 & 65.5 & 63.4 & 64.5 \\
\midrule
\multirow{3}{*}{(B)}
& Random labels (same judge calls, content scrambled) & 55.1 & 53.2 & 56.5 & 54.9 \\
& Structured-uninformative $w$ (reward-only heuristic) & 53.7 & 54.2 & 55.1 & 54.3 \\
& Magnitude-matched random $w$ & 52.3 & 53.4 & 54.2 & 53.3 \\
\midrule
(C) & Causal (future-blind) judge labels (no labels: 65.5, Table~\ref{tab:ablation_components}) & -- & -- & -- & 68.2 \\
\midrule
\multirow{2}{*}{(D)}
& Skill-SD, external-LLM budget matched to \methodname{} & -- & -- & -- & 65.2 \\
& Vanilla GRPO $+$ matched external-LLM budget & -- & -- & -- & 55.7 \\
\midrule
\multirow{2}{*}{(E)}
& Signed-$Q$ weight (judge can flip the update direction) & 69.6 & 70.2 & 66.5 & 68.8 \\
& Additive centered judge term (instead of $\times|Q|$) & 70.0 & 71.0 & 70.5 & 70.5 \\
\midrule
& \textit{ref:} Skill-SD (LLM teacher, as re-run) & 64.9 & 65.0 & 62.5 & 64.1 \\
& \textit{ref:} Vanilla GRPO & 50.9 & 55.0 & 51.6 & 52.5 \\
\bottomrule
\end{tabular}}
\caption{\textbf{Supervision controls on Qwen3-4B.} We vary how annotations enter training (A), their information content (B), access to future turns (C), external supervision budgets (D), and how the judge affects the advantage (E). Dashes denote unavailable benchmark breakdowns.}
\label{tab:supervision_sources}
\end{table}

The judge affects which actions the policy samples and how much credit those actions receive. Table~\ref{tab:supervision_sources} examines these channels separately.

\paragraph{Retrieval and weighting (A).}
With raw precedents balanced by final outcome and no judge, the policy reaches 64.5, close to Skill-SD at 64.1. Displaying annotations in retrieved examples brings the score to 68.8. Weighting the advantage without retrieval gives 67.5. Combining the two gives 72.0. The weighting-only run also removes the retrieved text, so these comparisons cannot establish an independent effect for each factor.

\paragraph{Label information (B).}
Scrambling labels while retaining the judge calls lowers pass@1 to 54.9. A reward-only heuristic scores 54.3 and random weights matched in magnitude score 53.3. All three trail even judge-free retrieval. In these runs, supplying misleading turn information can be worse than omitting annotations entirely.

\paragraph{Hindsight (C).}
A judge that sees only the prefix through the current turn reaches 68.2. This is 2.7 points above the trajectory-label ablation in Table~\ref{tab:ablation_components} and 3.8 below the full judge. A prefix can reveal an invalid argument immediately. The value of a detour or repair may only become clear after later actions.

\paragraph{External supervision (D).}
Matching the external model budget raises Skill-SD from 64.1 to 65.2 and Vanilla GRPO from 52.5 to 55.7. The remaining gaps are 6.8 and 16.3 points. These comparisons address spending under the tested allocation. A different way to use the same budget could change the outcome.

\subsection{Should the Judge Reverse the Advantage?}
\label{sec:sign_analysis}

Replacing $|Q|$ with $Q$ lets a negative judge score reverse the advantage. Mean pass@1 falls from 72.0 to 68.8 (Table~\ref{tab:supervision_sources}E). On AppWorld the drop is 4.4 points, compared with 1.8 on ALFWorld and 3.5 on Sokoban. A centered additive adjustment reaches 70.5. Removing the magnitude gate altogether gives 69.5 (Table~\ref{tab:ablation_components}). Among these variants, using the magnitude alone performs best.

\begin{table}[H]
\caption{\textbf{Training diagnostics for Qwen3-4B.} The first four rows report percentages among turns with nonzero advantage. The fifth row reports zero-variance groups separately. Dashes denote unavailable statistics.}
\label{tab:sign_alignment}
\centering
\small\renewcommand{\arraystretch}{1.16}
\begin{tabular}{lcccc}
\toprule
Statistic & AppWorld & ALFWorld & Sokoban & Overall \\
\midrule
$P(\CriticalError \mid \ahat_i>0)$ & 4.4 & 3.4 & 4.1 & 4.0 \\
$P(\ahat_i<0 \mid \CriticalError)$ & -- & -- & -- & 89.2 \\
$P(\Progress\text{ or }\Recovery \mid \ahat_i<0)$ & 18.1 & 19.2 & 19.5 & 18.9 \\
$\sgn(Q_{i,t})\neq\sgn(\ahat_i)$ rate & 3.4 & 7.2 & 5.5 & 5.4 \\
Zero-variance groups ($\ahat_i=0$) & 11.1 & 14.4 & 10.1 & 11.9 \\
\bottomrule
\end{tabular}
\end{table}

\paragraph{How often do local and global feedback conflict?}
Among turns with nonzero advantage, the signs of $Q$ and $\ahat$ differ on 5.4\% (Table~\ref{tab:sign_alignment}). This statistic measures agreement. A signed multiplier reverses the original advantage whenever $Q<0$, including when both signals are negative. In that case a local error in a poor rollout can receive positive credit.

The converse risk remains for nonnegative weights. Critical errors account for 4.0\% of turns in above-average rollouts. Viewed from the other direction, 10.8\% of critical errors occur in above-average rollouts. Progress or recovery accounts for 18.9\% of turns in below-average rollouts. Retaining these turns makes them available for future retrieval, but it does not correct the sign they receive in the current update.

\paragraph{What happens when rewards tie?}
In 11.9\% of groups, all siblings receive the same reward. Equation~\eqref{eq:grpo_advantage} then gives zero advantage to every rollout. Even a confident judgment cannot create an update through multiplication. The annotated turns can still enter memory and affect subsequent rollouts. For example, several failed attempts may expose different invalid arguments even if every attempt receives zero reward.

\subsection{Which Decisions Does the Judge Recognize?}
\label{sec:agreement}

\begin{figure}[t]
\centering
\includegraphics[width=\linewidth]{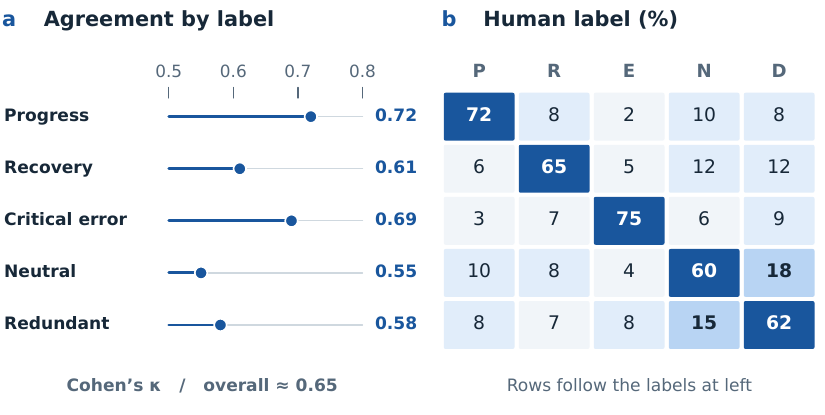}
\caption{\textbf{Human agreement on 100 turns.} (a) Approximate Cohen's $\kappa$ for each label. (b) Each row gives the percentage distribution of human labels conditional on the judge's label. Columns follow the row order, with P for progress, R for recovery, E for critical error, N for neutral, and D for redundant. Both the judge and the annotators saw the final outcome.}
\label{fig:agreement}
\end{figure}

On 100 manually labeled turns, overall Cohen's $\kappa$ is approximately 0.65 (Figure~\ref{fig:agreement}). The judge agrees most often with annotators on progress and critical errors by this measure. These two labels distinguish a productive step from a decision that creates a problem. Recognizing a recovery also requires identifying the earlier problem that the action fixes. Agreement on recovery is lower, at approximately 0.61.

\paragraph{Where do disagreements matter?}
The most frequent alternative to a judge label of neutral is redundant (18\% of judge-neutral turns). In the reverse direction, humans label 15\% of judge-redundant turns as neutral. The distinction has a relatively small effect on the multiplier. Holding $|Q|$ and $f$ fixed, exchanging the two labels changes $w$ by $0.2|Q|(1+0.2f)\leq0.24$. Confusing a critical error with a neutral turn can change $w$ by as much as 1.2 under the same conditions. These bounds isolate the categorical factor. They do not cover errors in the continuous score or changes to retrieved text.

\paragraph{What can agreement establish?}
This comparison tests whether humans and the model place the same label on a turn when both know how the episode ends. It cannot establish that the model would recognize the error before seeing its consequences. The prefix-only training result of 68.2 in Table~\ref{tab:supervision_sources} addresses that separate question. Nor does label agreement calibrate the magnitude of $Q$. The ablation without the magnitude gate provides a direct check on its contribution to training.

\paragraph{Why keep the original action?}
A label can identify a mistake without specifying how to fix it. In the meeting example, both a name supplied in place of an identifier and an invalid frequency receive the same error label. The two calls require different repairs. Preserving the arguments lets the policy compare each failure with a nearby success (Appendix~\ref{app:case_retrieval}). This distinction is consistent with the loss from replacing trajectories with summaries in Table~\ref{tab:ablation_components}.

\subsection{When Does the Extra Training Time Pay Off?}
\label{sec:wall}
\begin{figure}[t]
\centering
\includegraphics[width=\linewidth]{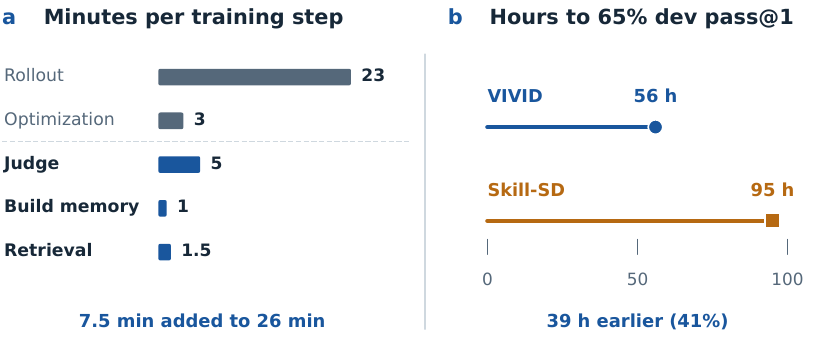}
\caption{\textbf{Two views of training cost.} (a) Minutes per step on Qwen3-4B. The first two operations are shared with Vanilla GRPO. (b) Cumulative hours to reach 65\% development pass@1, including Skill-SD's teacher calls. Figure~\ref{fig:cost_analysis} shows the full learning curves.}
\label{fig:wall}
\end{figure}

\paragraph{Fixed number of updates.}
Rollout and optimization take about 26 minutes per step. Judging adds five minutes, building memory adds one, and retrieval adds 1.5 (Figure~\ref{fig:wall}a). At 33.5 minutes per step, \methodname{} takes 29\% longer than Vanilla GRPO. The judge accounts for two thirds of the extra time. Even eliminating retrieval latency entirely would save only 1.5 minutes per step at this scale.

\paragraph{Fixed development score.}
The time comparison changes when the goal is to reach a given score. \methodname{} reaches 65\% development pass@1 in 56 hours, whereas Skill-SD takes 95 hours (Figure~\ref{fig:wall}b). The difference of 39 hours corresponds to a 41\% reduction relative to Skill-SD. This saving applies to one development target, not to the full training run.

\paragraph{Training without a judge.}
Without external calls, balanced retrieval gives 64.5 mean pass@1, compared with 52.5 for Vanilla GRPO. This recovers 12.0 of the 19.5 points separating GRPO from the full method. The judge-free configuration still requires an index and longer training prompts. Its runtime cannot be inferred simply by subtracting the judge's five minutes from a full step.

\paragraph{Growth of the store.}
The index grows throughout training, but the fraction of retrieved successes approaches one half well before the final update (Figure~\ref{fig:memory_dynamics}). Once both pools can supply the requested turns, further growth can change the similarity and diversity of matches without increasing the number of examples in a prompt. The number of tokens still depends on the length of the retrieved histories.

\section{Conclusion}
\label{sec:conclusion}
\label{sec:limitations}

A failed attempt can teach a policy which argument to change, even when the policy has no access to the attempt at test time. Across three backbones, \methodname{} improved on Skill-SD in all three environments. Ablations on two backbones showed that removing failures, compressing trajectories, or replacing turn labels with final outcomes each reduced accuracy. On Qwen3-4B the largest gaps over Skill-SD occurred on long trajectories.

\paragraph{Limitations.}
The method still shares one advantage across a rollout. A repair in a poor rollout can receive negative credit, and a mislabeled example can influence subsequent prompts. Human agreement was assessed on only 100 turns. Our time comparison covers a single development target, and the store grows throughout a 200-step run. We have yet to establish whether a bounded store can retain rare repairs and useful failures over longer runs (Appendix~\ref{app:memory_growth}).

\subsection*{Ethics Statement}
We study simulated environments and use 100 manually labeled turns to check the judge. Failed examples may expose the policy to unsafe actions. We identify these examples in the prompt, but incorrect actions can still be imitated or receive positive credit. Appendix~\ref{app:risks} discusses these risks and the cost of training.

\subsection*{Reproducibility Statement}
Appendix~\ref{app:implementation} gives the training settings, splits, and curriculum. Algorithm~\ref{alg:vivid} specifies when trajectories enter memory. Appendix~\ref{app:prompts} includes the judge prompt, one worked example, and the precedent format. We re-implemented Skill-SD under the shared protocol. We plan to release the training code, memory schema, annotation pipeline, seed logs, and human labels.

\subsection*{AI Use Statement}
We used generative AI to revise and restructure the manuscript, check consistency between tables and text, and write code for figures and tables. These editorial tools did not run the reported experiments. The authors take responsibility for the manuscript. Separately, GPT-4.1-mini serves as the offline judge in the training procedure (Section~\ref{sec:judge}).

\clearpage

\bibliography{vivid}
\bibliographystyle{plainnat}

\clearpage
\appendix
\raggedbottom

\section{Implementation Details}
\label{app:implementation}

\paragraph{Models and training backend.}
We use Qwen3-4B-Instruct-2507 \citep{yang2025qwen3} as the main backbone for all analyses, following Skill-SD \citep{wang2026skillsd} for direct comparability, and additionally evaluate Qwen3-1.7B and Llama-3.1-8B-Instruct \citep{grattafiori2024llama} (Table~\ref{tab:main_results_multi_model}); the three primary ablations are replicated on Llama-3.1-8B (Table~\ref{tab:ablation_components}). All models are trained with LoRA \citep{hu2022lora} of rank 32 applied to all attention and MLP projections. Training uses the Tinker asynchronous RL API with \texttt{loss\_fn="ppo"}, and rollout sampling uses the Tinker sampling client with the latest LoRA checkpoint at each step.

\begin{table}[H]
\caption{\textbf{Training and evaluation settings.} Shared settings apply where relevant to each method. The final rows describe \methodname{}.}
\label{tab:protocol}
\centering
\small
\setlength{\tabcolsep}{4pt}
\resizebox{\linewidth}{!}{%
\begin{tabular}{ll}
\toprule
Setting & Value \\
\midrule
Base model & Qwen3-4B-Instruct-2507; also Qwen3-1.7B, Llama-3.1-8B-Instruct \\
LoRA & rank 32, all attention $+$ MLP projections \\
Rollouts per task / sampling temperature & $G=4$ / $T_{\mathrm{sample}}=1.0$ \\
Training horizon / max new tokens & $H=10$ turns / 1024 tokens per turn \\
Optimization steps & 200 \\
Optimizer & AdamW, $\beta_1=0.9$, $\beta_2=0.95$, $\epsilon=10^{-8}$, lr $10^{-6}$ \\
Clipping (DAPO) & $\epsilon_l=0.2$, $\epsilon_h=0.28$ \\
AppWorld split & 90 train / 57 dev tasks \\
ALFWorld & standard train/eval splits, 50-turn limit \\
Sokoban & $6{\times}6$, two boxes; train depths 15/20/25 (30/50/20\%); test 64 levels, depth 25 \\
Evaluation & greedy ($T_{\mathrm{eval}}=0$), $H_{\mathrm{eval}}=40$, \textbf{retrieval-free} (no memory/retrieval/judge) \\
Seeds & $\geq$3 per cell; seed std $\approx$1.0 pass@1 \\
\midrule
\methodname{}-only settings & $K=8$ (4 success / 4 failed), $\lambda_{\mathrm{M}}=0.7$, $\leq$2 precedents per source task, \\
& $\omega$ as in Eq.~\eqref{eq:outcome_weights}, $\alpha=0.2$, judge GPT-4.1-mini; all fixed a priori \\
\bottomrule
\end{tabular}}
\end{table}

\paragraph{Rollout and optimization.}
For each task we sample $G=4$ trajectories at temperature $T_{\mathrm{sample}}=1.0$, with a maximum horizon of $H=10$ turns and 1024 max new tokens per turn. Cross-task rollouts are parallelized with an \texttt{asyncio.Semaphore} of 8, exploiting AppWorld's per-task state isolation; the $G$ samples for the same task are generated sequentially to avoid environment-state interference. We optimize with GRPO \citep{shao2024deepseekmath} and DAPO-style asymmetric clipping \citep{yu2025dapo}, $\epsilon_l=0.2$ and $\epsilon_h=0.28$. The optimizer is AdamW with $\beta_1=0.9$, $\beta_2=0.95$, $\epsilon=10^{-8}$, and learning rate $10^{-6}$. Each training step runs one \texttt{forward\_backward\_async} call followed by \texttt{optim\_step\_async}; we save sampler-eligible weights via \texttt{save\_weights\_for\_sampler} and resumable state via \texttt{save\_state}. Main runs use 200 training steps.

\paragraph{Memory and retrieval.}
State embeddings are computed with a frozen \texttt{all-MiniLM-L6-v2} encoder \citep{wang2020minilm}, producing 384-dimensional representations that we $\ell_2$-normalize and index with FAISS \citep{johnson2019billion,douze2024faiss} (exact inner-product search). At each rollout turn $t$ we encode the textual history $h_t$ and retrieve $K=8$ precedents with the balanced retriever, which targets a 50/50 split between successful and failed or partial trajectories, applies MMR diversity with $\lambda_{\mathrm{M}}=0.7$, and allows at most two precedents from the same source task. The retrieved precedents are prepended as a user-role message to the sampling prompt for the current turn only; they are not appended to the running chat history. We prevent self-retrieval by excluding the current \texttt{trajectory\_id}. To avoid sibling leakage, memory items produced at step $n$ are first stored in a \texttt{PendingBuffer} and become retrievable only at step $n+1$. Precedent retrieval is used during training rollouts only; evaluation never queries the store.

\paragraph{LLM judge.}
After rollouts complete, the judge annotates each trajectory with one batched call per trajectory. The output follows a strict JSON schema containing a 5-way outcome label, a bounded $Q\in[-1,1]$, and a 15--25 word reflection for each turn. The judge sees the task prompt, the full trajectory, and the final reward (the causal variant of Section~\ref{sec:supervision_sources} sees only the prefix up to the labeled turn). We use GPT-4.1-mini as the default judge, dispatch calls asynchronously with an \texttt{asyncio.Semaphore} of 10, and retry each call up to three times before skipping the trajectory; skipped trajectories are excluded from memory. Figure~\ref{fig:appendix_judge_choice} compares the reported per-run costs. Section~\ref{sec:agreement} reports agreement with human labels.

\paragraph{Per-turn weighting.}
For the full method, the per-turn weight and shaped advantage are those of Equation~\eqref{eq:turn_weight}, $w_{i,t}=\omega(o_{i,t})\,|Q_{i,t}|\,(1+\alpha f_{i,t})$ and $\ahat'_{i,t}=\ahat_i\,w_{i,t}$, with the outcome weights of Equation~\eqref{eq:outcome_weights} and $\alpha=0.2$. The fork score is the normalized Shannon entropy of schema-canonicalized sibling actions at the same turn position, $H(\text{sibling actions})/\log G$ (Section~\ref{sec:judge}). We clip $|Q_{i,t}|$ to $[0,1]$ to guard against occasional judge drift, so $w_{i,t}\in[0,1.8]$. The shaped advantage is passed to the clipped surrogate of Equation~\eqref{eq:vivid_loss}.

\paragraph{Baselines.}
Skill-SD is re-implemented from its description and run under the protocol of Table~\ref{tab:protocol}: same backbones, LoRA setup, rollout budget, optimization steps, optimizer, clipping, splits, Sokoban curriculum, and retrieval-free evaluation. Its skill-extraction teacher calls are included in its wall-clock accounting (Figure~\ref{fig:cost_analysis}, the ``memory build / summarizer'' stage). For the budget-matched rows of Table~\ref{tab:supervision_sources}, Skill-SD and Vanilla GRPO are each given an external supervision budget equal to \methodname{}'s judge budget, spent through their own external-LLM interface (Skill-SD's skill-extraction teacher, and LLM feedback without per-turn structure for GRPO).

\paragraph{Hyperparameter selection.}
$\omega$, $\alpha$, $K$, $\lambda_{\mathrm{M}}$, and the per-task cap were fixed a priori and were not tuned on any evaluation split. The sensitivity analysis of Appendix~\ref{app:hyperparams} is a post-hoc robustness check around these defaults, not a selection procedure, so there is no dev-set selection on the 57-task AppWorld dev set.

\section{Training Algorithm}
\label{app:algorithm}

\begin{algorithm}[H]
\caption{\methodname{} training with reward-consistent turn-level advantage shaping}
\label{alg:vivid}
\begin{algorithmic}[1]
\State \textbf{Input:} policy $\pi_\theta$, memory store $\mathcal{M}$, pending buffer $\mathcal{P}$, embedder $E$, judge $J$, environment $\mathcal{E}$
\State \textbf{Hyperparameters:} group size $G$, horizon $H$, retrieval size $K$, MMR coefficient $\lambda_{\mathrm{M}}$, fork coefficient $\alpha$, outcome weights $\omega$
\For{training step $n=1,\ldots,N_{\mathrm{steps}}$}
    \State Promote all items in $\mathcal{P}$ into $\mathcal{M}$ and clear $\mathcal{P}$ \Comment{iteration boundary}
    \For{each task $x$ in the batch}
        \For{sample $i=1,\ldots,G$}
            \State Initialize interaction history $h_{i,0}$
            \For{turn $t=0,\ldots,H-1$}
                \If{$\mathcal{M}$ is not empty}
                    \State $e_{i,t}\gets E(h_{i,t})$; retrieve $K$ precedents $P_{i,t}$ (balanced MMR, Sec.~\ref{sec:retrieval})
                    \State Build the sampling prompt from $h_{i,t}$ and $P_{i,t}$ (this turn only)
                \Else
                    \State Build the sampling prompt from $h_{i,t}$
                \EndIf
                \State Sample thought and action from $\pi_\theta$; execute in $\mathcal{E}$; append observation to $h_{i,t+1}$
                \If{$\mathcal{E}$ terminates} \State \textbf{break} \EndIf
            \EndFor
            \State Record rollout $\tau_i$ and verified reward $R_i$
        \EndFor
        \State Compute group-relative advantages $\{\ahat_i\}_{i=1}^{G}$ (Eq.~\ref{eq:grpo_advantage})
        \State Compute fork scores $\{f_{i,t}\}$ from canonicalized sibling-action entropy (Eq.~\ref{eq:fork_score})
    \EndFor
    \For{each collected rollout $\tau_i$}
        \State Annotate all turns with $J$ (offline, hindsight): $\{(o_{i,t},Q_{i,t},\rho_{i,t})\}_t$
    \EndFor
    \For{each turn $(i,t)$}
        \State $w_{i,t}\gets\omega(o_{i,t})\,|Q_{i,t}|\,(1+\alpha f_{i,t})$;\quad $\ahat'_{i,t}\gets\ahat_i\,w_{i,t}$ \Comment{$\ahat'_{i,t}\ahat_i\geq 0$}
    \EndFor
    \State Update $\theta$ with the clipped surrogate of Eq.~\ref{eq:vivid_loss} using $\ahat'$
    \State Convert annotated rollouts into memory items and append them to $\mathcal{P}$
\EndFor
\State \textbf{Evaluation:} run $\pi_\theta$ greedily with no retrieval, no memory, and no judge
\end{algorithmic}
\end{algorithm}

\clearpage\section{Additional Results}
\label{app:additional_results}

All results in this appendix use the evaluation protocol of Table~\ref{tab:protocol} (retrieval-free, $\geq$3 seeds) unless otherwise noted.

\subsection{Main Results Across Backbones}
\label{app:scaling}

\begin{figure}[H]
\centering
\includegraphics[width=\linewidth]{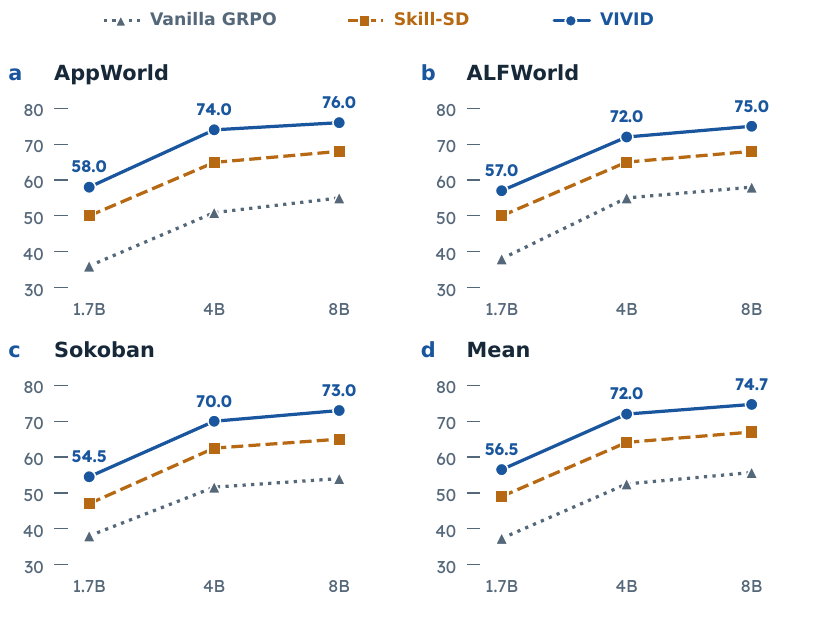}
\caption{\textbf{Pass@1 (\%) by backbone.} The horizontal positions denote Qwen3-1.7B, Qwen3-4B, and Llama-3.1-8B. Lines connect the three observed backbones for each method. Panel (d) gives the unweighted benchmark mean (Table~\ref{tab:main_results_multi_model}).}
\label{fig:main_results}
\end{figure}

From Qwen3-1.7B to Qwen3-4B, mean pass@1 rises by 15.5 points for \methodname{} and 15.1 for Skill-SD. The Llama scores for these methods differ by 7.7 points. Comparisons between model families also vary architecture and training history, so they cannot isolate scale.

\paragraph{Domain-level analysis.}
On Sokoban, the gain over Skill-SD is 7.5, 7.5, and 8.0 points in order of increasing backbone size. This consistency contrasts with Skill-Aug GRPO, which trails Vanilla GRPO on Sokoban for all three backbones.

\clearpage\subsection{Memory Composition}
\label{app:failure_memory_fig}

\begin{figure}[H]
\centering
\includegraphics[width=\linewidth]{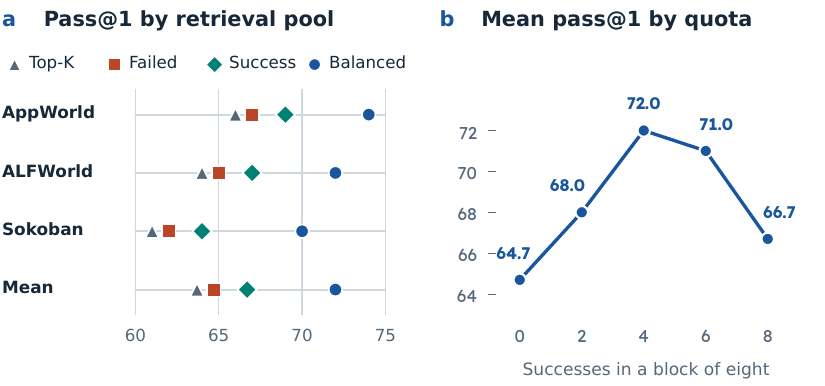}
\caption{\textbf{Retrieval composition on Qwen3-4B.} (a) Pass@1 (\%) for each pool. (b) Mean pass@1 (\%) as the number of successes in an eight-turn block varies (Table~\ref{tab:failure_memory}).}
\label{fig:failure_memory}
\end{figure}

\subsection{Training Cost and Dynamics}
\label{app:dynamics_cost}

\begin{figure}[H]
\centering
\includegraphics[width=\linewidth]{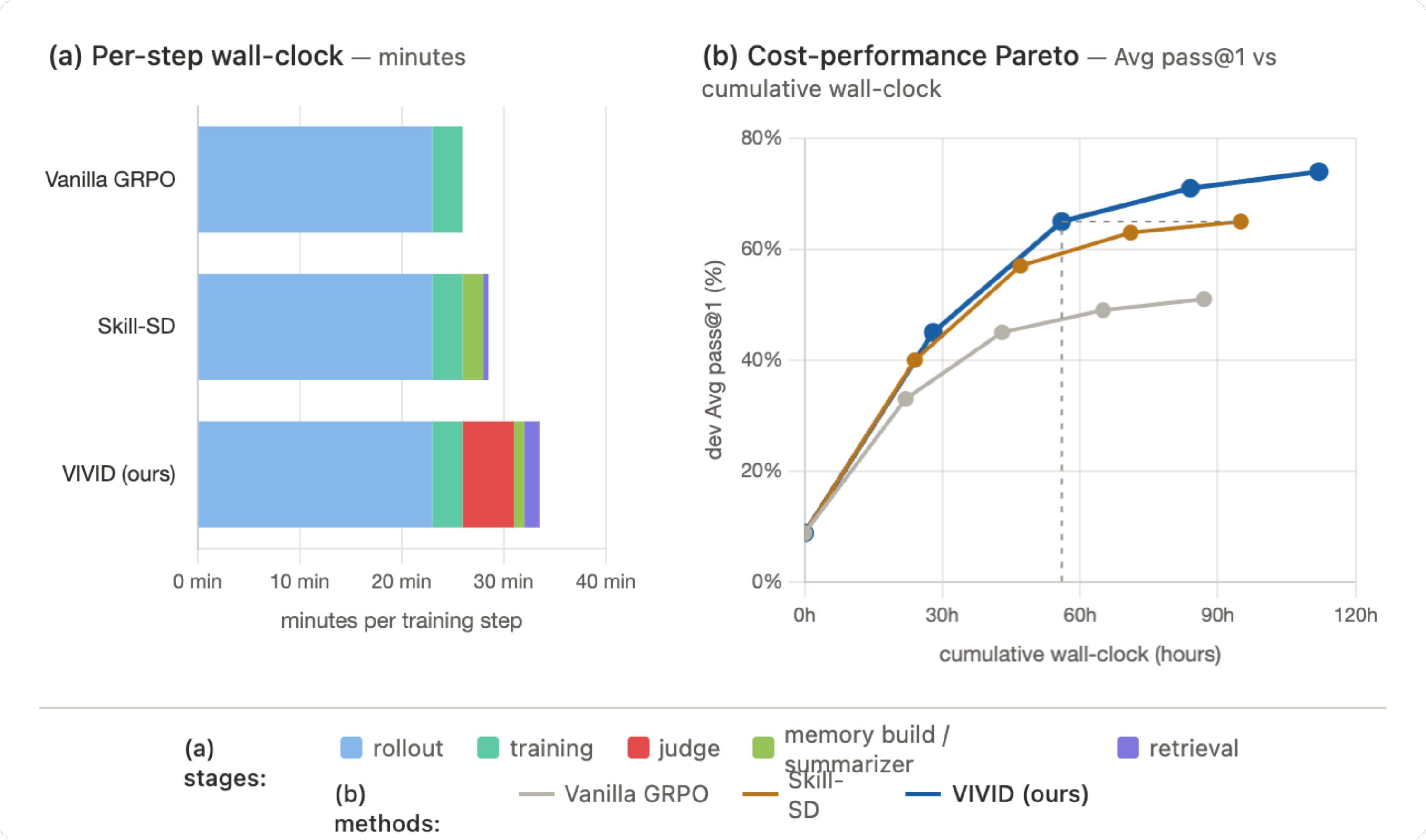}
\caption{\textbf{Training cost.} Skill-SD includes teacher time in memory construction. The dashed line marks the 56 hours \methodname{} needs to reach 65\% development pass@1.}
\label{fig:cost_analysis}
\end{figure}

\begin{figure}[H]
\centering
\includegraphics[width=\linewidth]{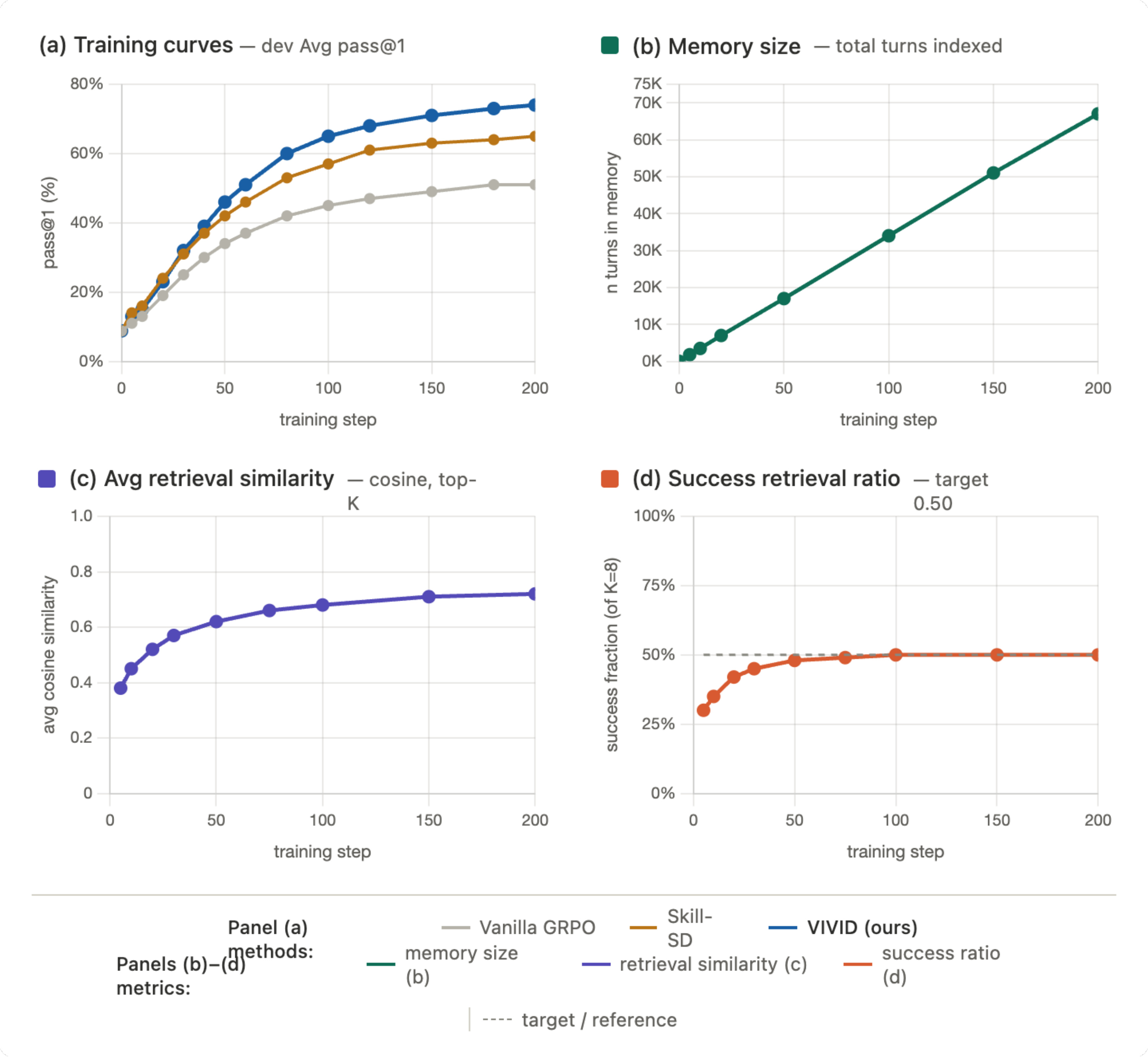}
\caption{\textbf{Training dynamics and memory diagnostics} (Qwen3-4B). (a)~Dev average pass@1 (retrieval-free) during training. (b)~Indexed turns in the store. (c)~Average cosine similarity of retrieved precedents. (d)~Fraction of successful precedents in each retrieved block, converging to the 0.5 target. \methodname{} improves steadily as memory grows and keeps a clear gap over Vanilla GRPO and Skill-SD once the store is populated.}
\label{fig:memory_dynamics}
\end{figure}

Figures~\ref{fig:memory_dynamics} and \ref{fig:cost_analysis} support Sections~\ref{sec:main_results} and \ref{sec:supervision_sources}. The number of indexed turns increases throughout training, average retrieval similarity rises as the store becomes denser, and the success-retrieval ratio moves toward the 0.5 target, so the retriever increasingly supplies a controlled mixture of successful and failed precedents. On cost, one training step takes 23 minutes for rollout, 3 minutes for optimization, 5 minutes for judging, 1 minute for memory construction, and 1.5 minutes for retrieval.

\subsection{Scaling, Repetition, Memory Size, and Transfer}
\label{app:scaling_transfer}

\begin{figure}[H]
\centering
\includegraphics[width=\linewidth]{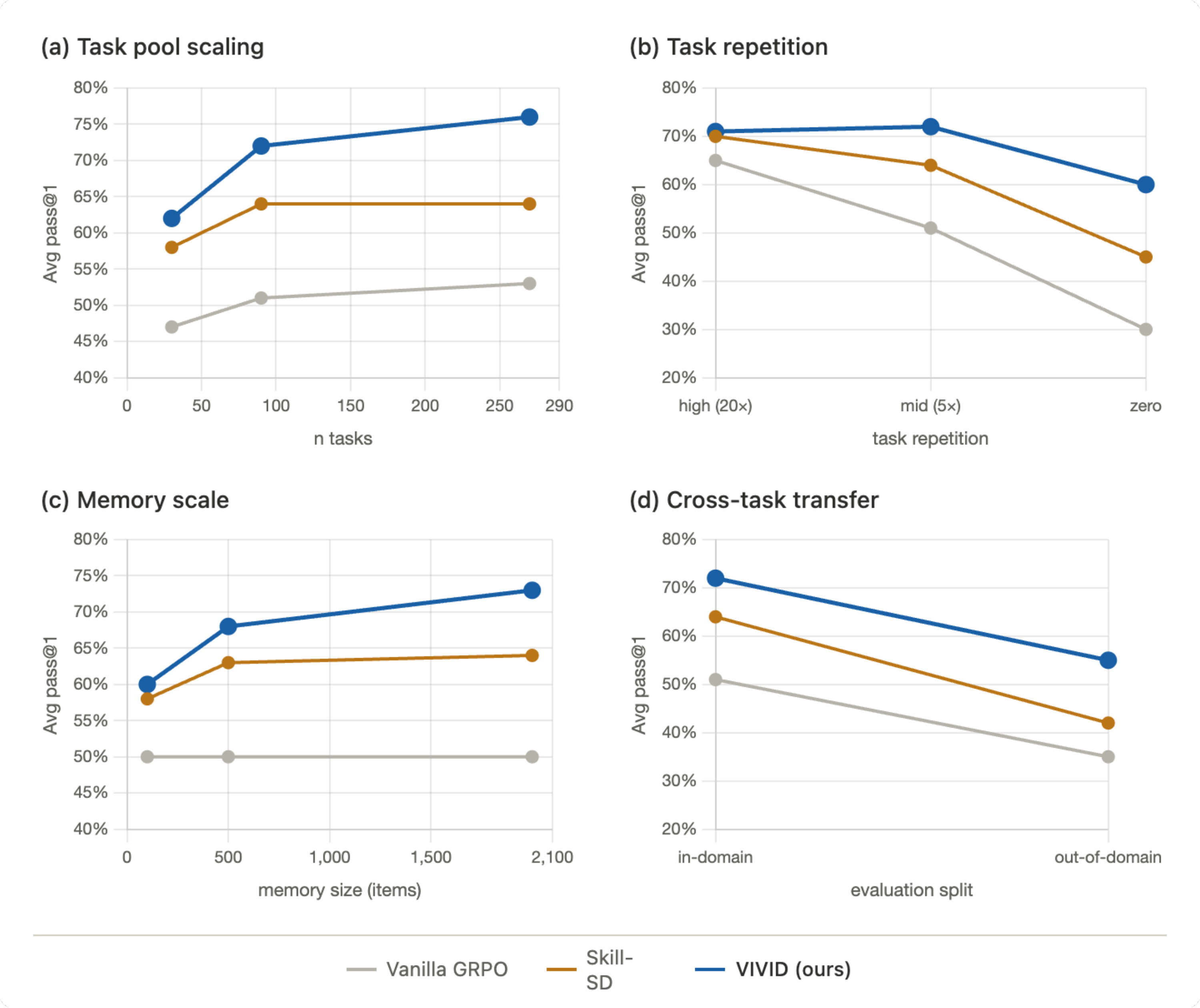}
\caption{\textbf{Scaling and transfer analysis.} \methodname{} improves with larger task pools and larger memory stores, degrades more gracefully when task repetition is reduced, and remains strongest under out-of-domain evaluation.}
\label{fig:appendix_scaling_transfer}
\end{figure}

In Figure~\ref{fig:appendix_scaling_transfer}, a larger task pool and a larger store both coincide with higher pass@1 for \methodname{}. With 90 AppWorld training tasks and approximately 34,000 indexed turns, the store can contain many visits to similar states. The per-task cap and MMR limit repetition in a single block. Neither excludes near-duplicates from other tasks. The zero-repetition and out-of-domain comparisons therefore test two forms of generalization without ruling out local state overlap.

\subsection{Hyperparameter Sensitivity}
\label{app:hyperparams}

\begin{figure}[H]
\centering
\includegraphics[width=\linewidth]{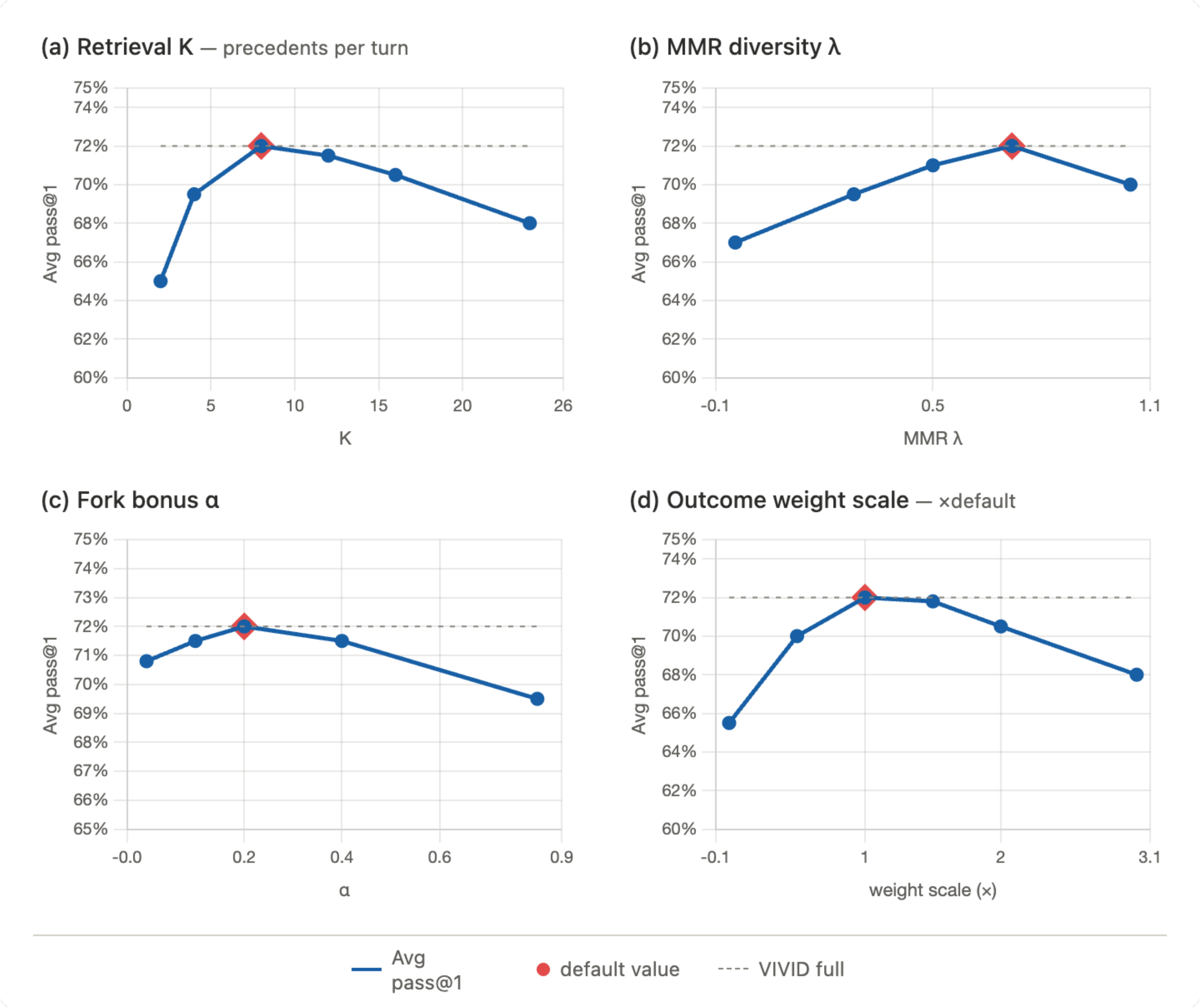}
\caption{\textbf{Hyperparameter sensitivity} (post-hoc; red markers denote the a-priori defaults used in all experiments). \methodname{} is stable near the defaults, with best performance around $K=8$, moderate MMR diversity, a small fork bonus, and the default outcome-weight scale.}
\label{fig:appendix_hyperparams}
\end{figure}

Figure~\ref{fig:appendix_hyperparams} reports sensitivity to retrieval size $K$, MMR coefficient $\lambda_{\mathrm{M}}$, fork bonus $\alpha$, and outcome-weight scale; the success/failure quota sweep is in Table~\ref{tab:failure_memory}. Performance is stable around the default configuration. Retrieval size peaks at $K=8$: too few precedents provide limited context and too many introduce noise. Moderate MMR diversity and a small fork bonus work best. Outcome weights show a clear optimum near the default scale, confirming that turn labels are useful but should not dominate the policy gradient. These sweeps were run after the defaults were fixed and were not used to select them.

\subsection{Judge Label Distribution}
\label{app:judge_labels}

\begin{figure}[H]
\centering
\includegraphics[width=\linewidth]{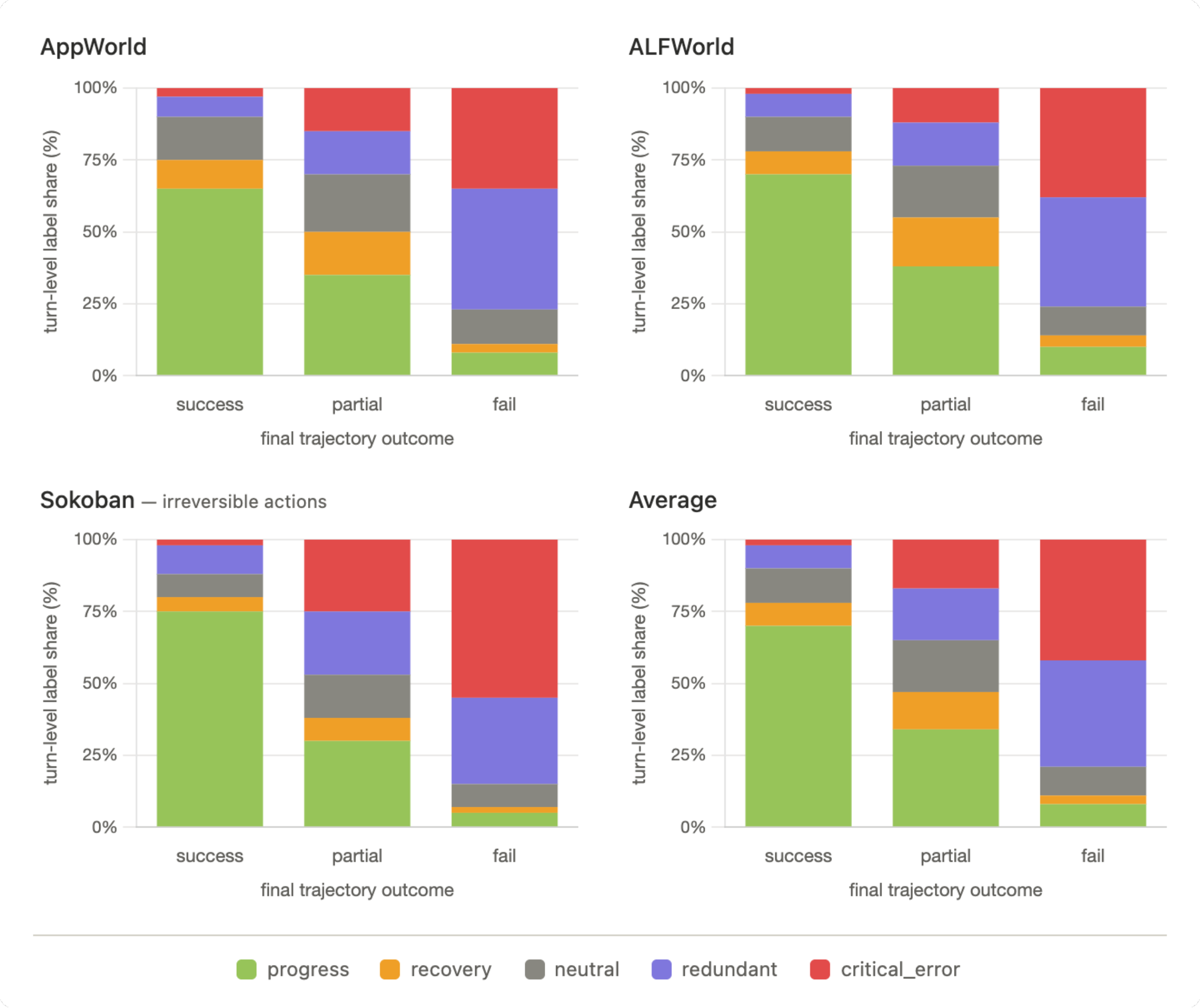}
\caption{\textbf{Distribution of judge outcome labels by final trajectory outcome.} Successful trajectories are dominated by \Progress{} labels, failed trajectories contain larger shares of \CriticalError{} and \Redundant{} labels, and partial trajectories show mixed distributions.}
\label{fig:judge_labels}
\end{figure}

Figure~\ref{fig:judge_labels} shows variation within each trajectory outcome. The reported conditional entropies $H(\text{label}\mid\text{outcome})$ are 0.78 for AppWorld, 0.81 for ALFWorld, and 0.82 for Sokoban (0.80 overall, in the original log units). Failed attempts include progress and recovery, while successful attempts include redundant turns. The distribution alone cannot tell us whether labels guide learning. Table~\ref{tab:supervision_sources} tests their value by perturbing the annotations.

\subsection{Judge Choice and Cost--Performance Trade-off}
\label{app:judge_choice}

\begin{figure}[H]
\centering
\includegraphics[width=0.88\linewidth]{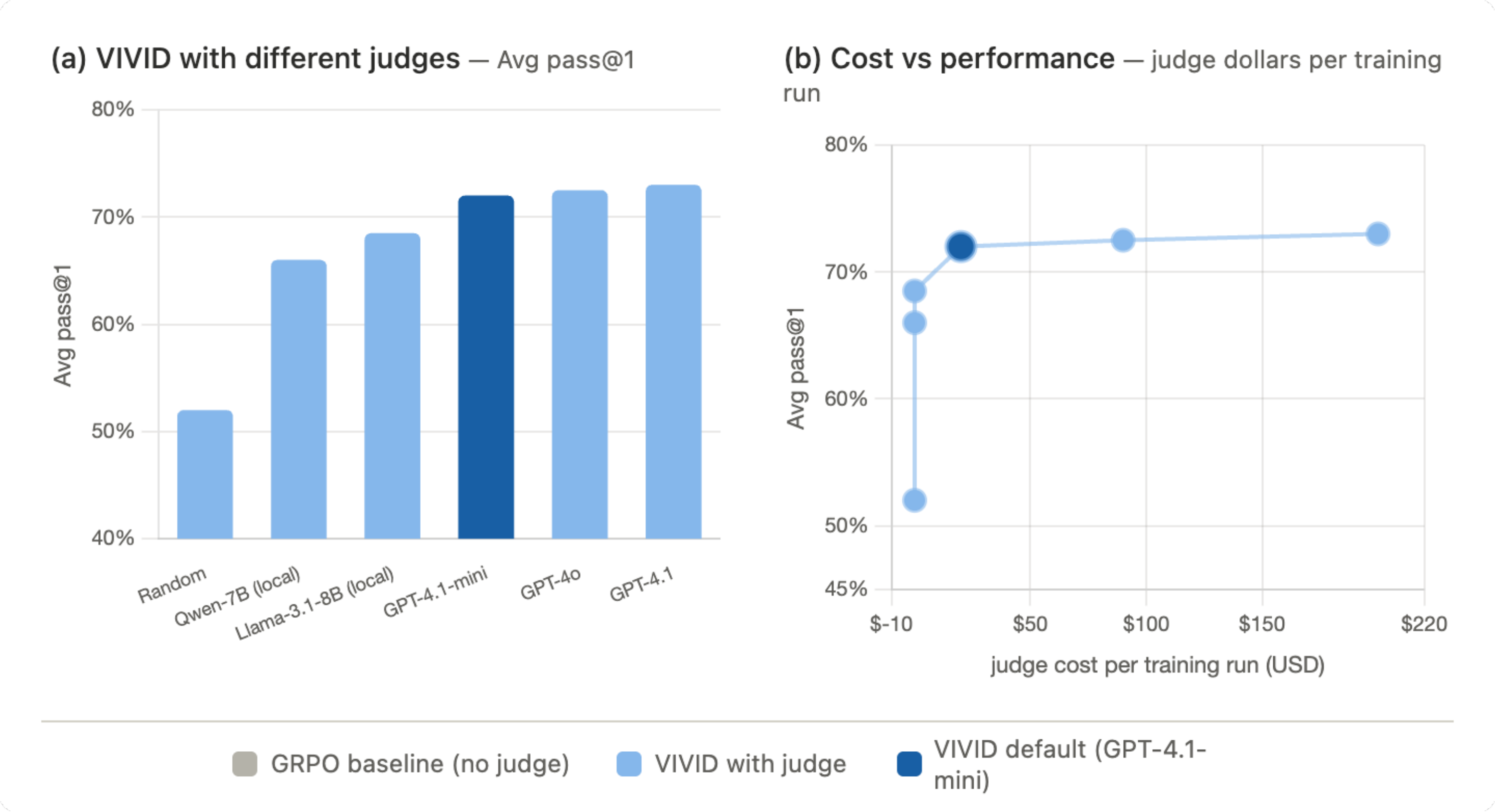}
\caption{\textbf{Judge choice and cost--performance trade-off.} Random labels underperform, local judges provide moderate gains, and GPT-4.1-mini offers the best trade-off between accuracy and judge cost; larger judges provide only small additional gains.}
\label{fig:appendix_judge_choice}
\end{figure}

The two local judges outperform random labels in Figure~\ref{fig:appendix_judge_choice}. Larger API models provide smaller additional gains over GPT-4.1-mini at higher reported cost. For a comparison without external calls, the judge-free retrieval row of Table~\ref{tab:supervision_sources} reaches 64.5.

\subsection{Trajectory Length Analysis}
\label{app:length_analysis}

\begin{figure}[H]
\centering
\includegraphics[width=\linewidth]{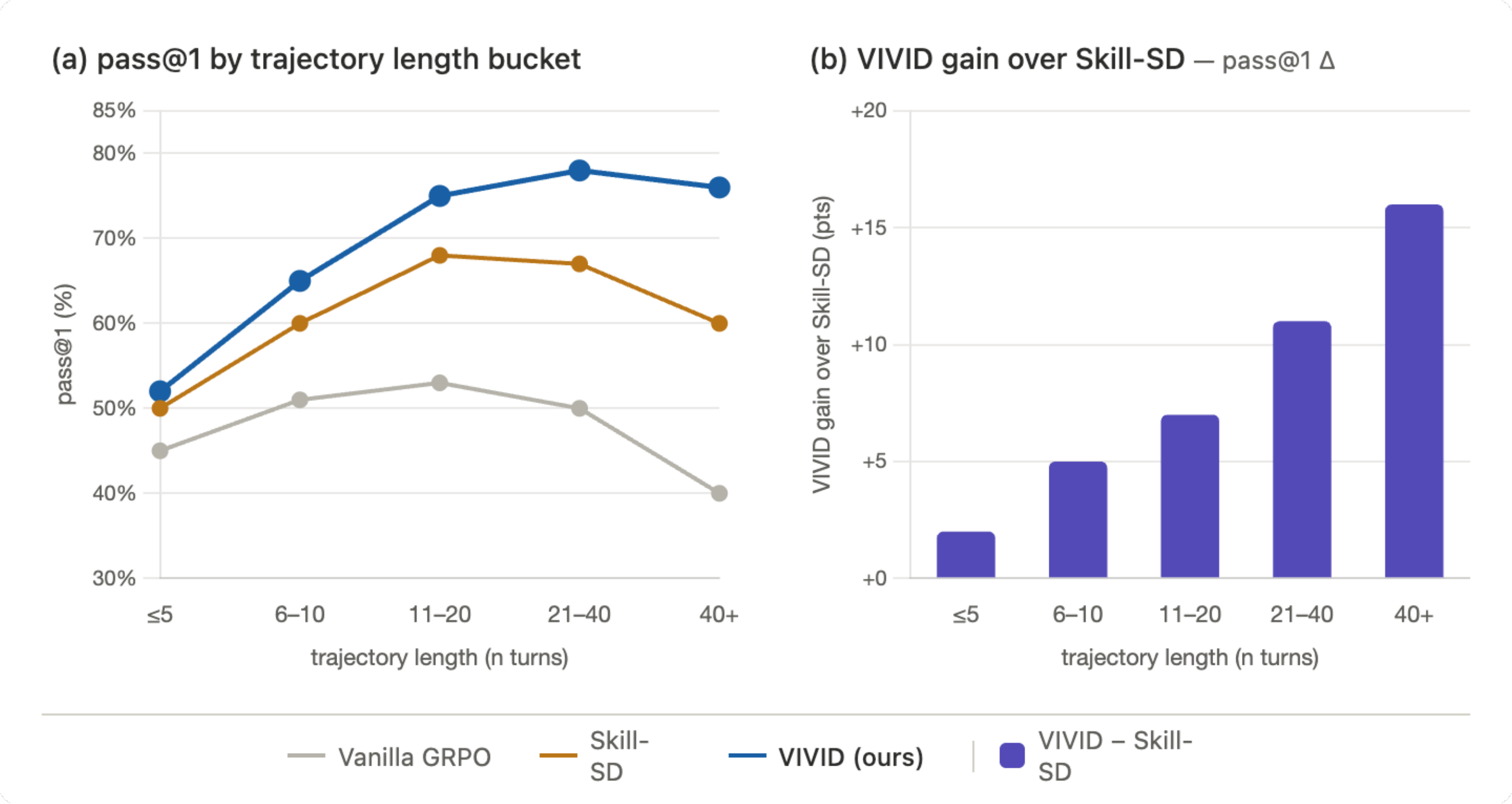}
\caption{\textbf{Trajectory length analysis.} \methodname{} outperforms baselines in every length bucket, with larger gains over Skill-SD on longer trajectories, where long-horizon credit assignment is hardest.}
\label{fig:appendix_length_analysis}
\end{figure}

Figure~\ref{fig:appendix_length_analysis} shows both the absolute scores and the gap summarized in Figure~\ref{fig:evidence}. The two longest bins show larger gaps than any of the first three. These are descriptive comparisons across observed lengths.

\section{Memory Growth, Retrieval Cost, and Pruning}
\label{app:memory_growth}

\paragraph{Evaluation footprint.}
The deployed policy carries no store. A larger training store may change the learned parameters, but it adds no retrieval latency or storage at evaluation. During training, $K$ limits the number of examples. The token count can vary with their content.

\paragraph{Training-time cost at the tested scale.}
Memory construction and retrieval together account for 2.5 of 33.5 minutes per training step. Exact inner-product search over 384-dimensional vectors scales linearly with the number of indexed turns for a fixed query count. An approximate index could reduce search time but would change which precedents the policy sees.

\paragraph{What bounds low-quality accumulation today.}
Three train-time mechanisms already control the composition of any precedent block: 50/50 balancing, MMR diversity to suppress near-duplicates, and a per-source-task cap so that no single task dominates. One axis they do not target is staleness: as the policy improves, early precedents become off-policy relative to the current policy. Reporting the age and policy-version distribution of retrieved precedents and adding a recency-aware refresh are the natural next steps; our claims are scoped to the tested horizon of 200 steps.

\paragraph{A design constraint for pruning.}
A bounded store could reserve space for both successful and failed trajectories. The quota experiment motivates this design, but it varies the retrieved set and does not test eviction. Comparing a balanced cap with recency-based eviction would show whether rare recovery examples survive as the policy improves.

\section{Potential Risks}
\label{app:risks}

\paragraph{Propagation of harmful or incorrect behavior.}
Because \methodname{} stores failed trajectories as well as successful ones, the training-time memory can contain incorrect, unsafe, or undesirable actions. The balanced retriever marks failed precedents as patterns to avoid, turn-level shaping never reinforces a turn against the verified reward, and the deployed policy carries no memory; nevertheless a model may still imitate a retrieved failure during training rollouts if the context is ambiguous. Deployments in high-stakes environments should filter unsafe actions, separate negative precedents clearly in the prompt, and audit retrieved examples.

\paragraph{Judge bias and annotation errors.}
Judge errors change the weight of a turn and can also influence future rollouts through retrieved text. The weight bound applies only to the direct multiplier. It places no corresponding bound on future action choices. Human audits and task-specific checks could help detect systematic annotation errors.

\paragraph{Compute and accessibility.}
The LLM judge adds training-time cost. Although \methodname{} reaches target performance faster in wall-clock time, the judge cost may limit accessibility for researchers with smaller budgets. Cheaper local judges, distilled judges, selective judging, and the judge-free configuration (which already matches Skill-SD) are ways to reduce this cost.

\section{Prompts}
\label{app:prompts}

\begin{figure}[H]
\centering
\begin{tcolorbox}[
  title=Judge prompt (per-turn outcome and $Q$ annotation),
  fonttitle=\bfseries,
  rounded corners,
  width=\textwidth,
  fontupper=\small
]
You are an expert evaluator for multi-turn LLM agent trajectories. Given the task description, the full trajectory, and the final reward, annotate \textbf{each turn} with an outcome label, a continuous value $Q$, and a one-sentence reflection. \\[4pt]
\textbf{Inputs:} \\
- \texttt{task}: \{task\_prompt\} \\
- \texttt{trajectory}: \{list of (turn\_id, thought, action, execution\_result)\} \\
- \texttt{final\_reward}: \{0.0--1.0\} \\[4pt]
\textbf{Outcome categories (assign exactly one per turn):} \\
- \Progress{}: turn meaningfully advances toward the goal. \\
- \Recovery{}: turn corrects a prior mistake or recovers from an error state. \\
- \CriticalError{}: turn introduces a significant problem (wrong API call, incorrect assumption, irreversible damage). \\
- \Neutral{}: turn neither helps nor hurts (e.g., exploratory information-gathering with no commitment). \\
- \Redundant{}: turn repeats prior information or makes no state change. \\[4pt]
\textbf{$Q$ calibration ($Q\in[-1,1]$):} \\
- $Q\approx+1.0$: clearly the right action; alternatives would have been worse. \\
- $Q\approx+0.5$: helpful but not unique; alternatives would have also worked. \\
- $Q\approx0.0$: neutral. \\
- $Q\approx-0.5$: suboptimal; a better action was available. \\
- $Q\approx-1.0$: clearly wrong; led to or will lead to failure. \\[4pt]
\textbf{Reflection:} a 15--25 word diagnostic explaining the assigned outcome. Be concrete about \emph{what state} the turn was in and \emph{why} the chosen action received this label. \\[4pt]
\textbf{Output format (strict JSON):} \\
\texttt{[\{"turn\_id": int, "outcome": str, "Q": float, "reflection": str\}, \ldots]} \\[4pt]
You will see three labeled examples below before annotating the target trajectory. The judge has access to the \emph{final reward}, so a turn that looked productive but led to failure should be labeled \CriticalError{} or \Redundant{}, not \Progress{}.
\end{tcolorbox}
\caption{\textbf{Prompt template for the per-turn LLM judge.} The same prompt is used across AppWorld, ALFWorld, and Sokoban; only the few-shot examples are benchmark-specific. The causal judge of Section~\ref{sec:supervision_sources} receives the same instructions but only the prefix up to the labeled turn and no final reward.}
\label{fig:judge_prompt}
\end{figure}

\begin{figure}[H]
\centering
\begin{tcolorbox}[
  title=Judge few-shot example,
  fonttitle=\bfseries,
  rounded corners,
  width=\textwidth,
  fontupper=\small
]
\textbf{Task:} ``Find my mom's birthday and add a reminder to my calendar one week before.'' \\
\textbf{Final reward:} 0.5 (calendar reminder created, but date off by one day) \\[4pt]
\textbf{Turn 0:} \\
\quad \textit{thought:} I need to find my mom's contact first. \\
\quad \textit{action:} \texttt{apis.contacts.search(name="mom")} \\
\quad \textit{result:} \texttt{[\{id: "c\_47", name: "Mom", birthday: "1968-04-15"\}]} \\[2pt]
\textbf{Turn 1:} \\
\quad \textit{thought:} The birthday is April 15. The reminder should be April 8. \\
\quad \textit{action:} \texttt{apis.calendar.add\_event(date="2024-04-09", title="Mom's birthday in 1 week")} \\
\quad \textit{result:} \texttt{\{success: True, event\_id: "e\_812"\}} \\[2pt]
\textbf{Turn 2:} \\
\quad \textit{thought:} Wait, April 15 minus 7 days is April 8, not April 9. Let me fix it. \\
\quad \textit{action:} \texttt{apis.calendar.update\_event(id="e\_812", date="2024-04-08")} \\
\quad \textit{result:} \texttt{\{success: True\}} \\[6pt]
\textbf{Expected output:} \\
\texttt{[}\\
\quad \texttt{\{"turn\_id": 0, "outcome": "progress", "Q": 0.9, "reflection": "Correctly identifies the need to look up contact information before scheduling; the natural first step."\},} \\
\quad \texttt{\{"turn\_id": 1, "outcome": "critical\_error", "Q": -0.6, "reflection": "Off-by-one date arithmetic; April 15 minus 7 days is April 8, not April 9. Schedules wrong day."\},} \\
\quad \texttt{\{"turn\_id": 2, "outcome": "recovery", "Q": 0.7, "reflection": "Agent self-corrects the arithmetic error and updates the event to the correct date. Reward is partial due to wasted turn."\}} \\
\texttt{]}
\end{tcolorbox}
\caption{\textbf{One of three judge few-shot examples.} The other two cover (i) a fully successful trajectory and (ii) a failure with two consecutive \CriticalError{} turns.}
\label{fig:judge_fewshot}
\end{figure}

\begin{figure}[H]
\centering
\begin{tcolorbox}[
  title=Precedent block prepended to the sampling prompt at each training-rollout turn,
  fonttitle=\bfseries,
  rounded corners,
  width=\textwidth,
  fontupper=\small
]
\texttt{[RELEVANT PRECEDENTS]} \\
Below are similar states from past trajectories. Consider their outcomes when deciding the next action. \\[6pt]
\texttt{===== Successful Precedents =====} \\[4pt]
\textbf{Precedent S1} (similar state from task \texttt{"smart\_home\_001"}, step 12): \\
\quad [last 3 turns before the precedent, verbatim] \\
$\rightarrow$ The agent took: \texttt{apis.smart\_home.set\_temperature(room="living", temp=72)} \\
$\rightarrow$ This led to: \Progress{}. Agent correctly identified room from prior context. \\
$\rightarrow$ At this state, alternative successful actions included: \texttt{apis.smart\_home.get\_status("living")} \\[6pt]
\textbf{Precedent S2} (similar state from task \texttt{"reminder\_set\_034"}, step 5): \\
\quad [\ldots] \\[6pt]
\texttt{===== Failed Precedents =====} \\[4pt]
\textbf{Precedent F1} (similar state from task \texttt{"smart\_home\_007"}, step 8): \\
\quad [last 3 turns before the precedent, verbatim] \\
$\rightarrow$ The agent took: \texttt{apis.smart\_home.set\_temperature(room=None, temp=72)} \\
$\rightarrow$ This led to: \CriticalError{}. Used a placeholder room name without looking up the actual room. \\
$\rightarrow$ Avoid this pattern. \\[6pt]
\textbf{Precedent F2} (similar state from task \texttt{"contacts\_lookup\_022"}, step 11): \\
\quad [\ldots] \\[6pt]
\texttt{[INSTRUCTION]} \\
Based on the task, current state, and precedents above, produce the next thought and action. Learn from successful patterns and avoid failure patterns.
\end{tcolorbox}
\caption{\textbf{Precedent block format.} $K=8$ precedents are organized into a successful pool ($K/2$ slots) and a failed pool ($K/2$ slots). The block is injected as a user-role message for the current turn only and does not persist into the running chat history (each turn retrieves fresh). In the judge-free retrieval control of Table~\ref{tab:supervision_sources}, the ``This led to: \ldots'' outcome tags and reflections are stripped and pools are formed from the verified reward alone. The block is never used at evaluation time.}
\label{fig:precedent_block}
\end{figure}

\clearpage\section{Qualitative Analysis}
\label{app:cases}

\subsection{Critical Error to Recovery}
\label{app:case_recovery}

The AppWorld task asks for a reminder seven days before April 15. A lookup returns the correct birthday, and the agent successfully creates an event. The API checks whether the request is valid, so it accepts April 9 even though the requested date is April 8. The agent then changes the existing event. A second creation would risk leaving both reminders on the calendar. Figure~\ref{fig:case_recovery} follows the three decisions from the judge example in Appendix~\ref{app:prompts}.

\paragraph{Separating local scores from group rewards.}
The final reward is 0.5. This does not determine the sign of the advantage because the other attempts set the group mean. The same repair receives positive credit if the mean is below 0.5 and negative credit if it is above 0.5. The judge's positive score for the repair affects its weight in either case.
\begin{figure}[H]
\centering
\includegraphics[width=\linewidth]{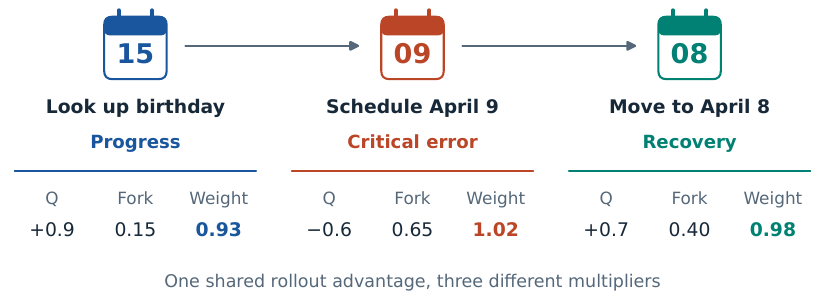}
\caption{\textbf{An error and a repair.} Illustrative turn weights for a partial success. Each weight multiplies the same rollout advantage.}
\label{fig:case_recovery}
\end{figure}

\paragraph{Why the error and lookup have similar weights.}
Before the fork bonus, the progress turn has weight $1.0\times0.9=0.90$, the critical error has weight $1.5\times0.6=0.90$, and the repair has weight $1.3\times0.7=0.91$. Here the higher outcome coefficient for a critical error offsets the smaller absolute judge score. The small differences among the illustrated multipliers therefore reflect mostly the fork factor.

\paragraph{Which fork scores can arise?}
For four siblings that all reach the same turn index, the five partitions of the action counts yield a discrete set of scores. The continuous values in Figure~\ref{fig:case_recovery} illustrate the formula and are not empirical entropy estimates for a group of four. The following calculation uses the possible counts directly. Each column holds the turn label and $Q$ fixed and changes only the sibling actions.

\begin{center}
\small
\begin{tabular}{lrrrr}
\toprule
Sibling counts & $f_t$ & Lookup & Error & Repair \\
\midrule
$4$ & 0.000 & 0.900 & 0.900 & 0.910 \\
$3+1$ & 0.406 & 0.973 & 0.973 & 0.984 \\
$2+2$ & 0.500 & 0.990 & 0.990 & 1.001 \\
$2+1+1$ & 0.750 & 1.035 & 1.035 & 1.047 \\
$1+1+1+1$ & 1.000 & 1.080 & 1.080 & 1.092 \\
\bottomrule
\end{tabular}
\end{center}

\clearpage\subsection{Retrieved Precedents Example}
\label{app:case_retrieval}

\begin{figure}[H]
\centering
\includegraphics[width=\linewidth]{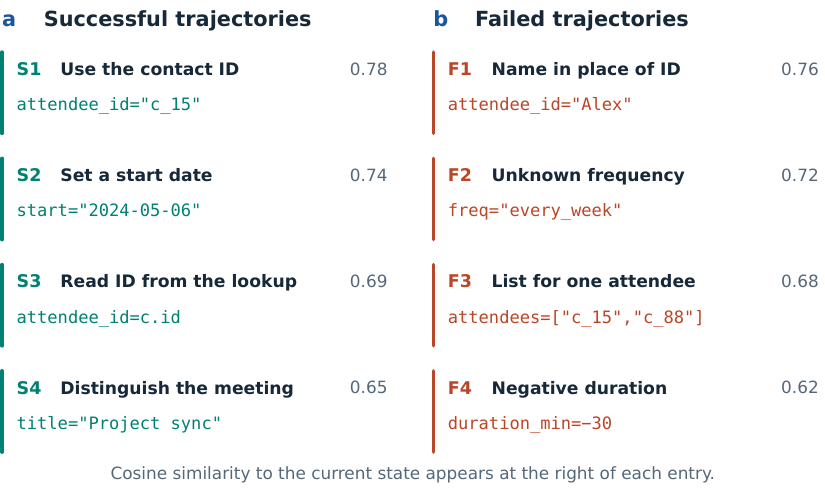}
\caption{\textbf{Retrieved turns.} Four successes (S) and four failures (F) supply examples of API arguments and their consequences.}
\label{fig:case_retrieval}
\end{figure}

A successful example (S1) and an error (F1) have cosine similarities of 0.78 and 0.76 to the same query. Both call the recurring meeting API. The first supplies a contact identifier and the second supplies a name. Figure~\ref{fig:case_retrieval} summarizes all eight precedents.

\subsection{Precedent Injection During Training Rollouts}
\label{app:case_before_after}

\begin{figure}[H]
\centering
\includegraphics[width=\linewidth]{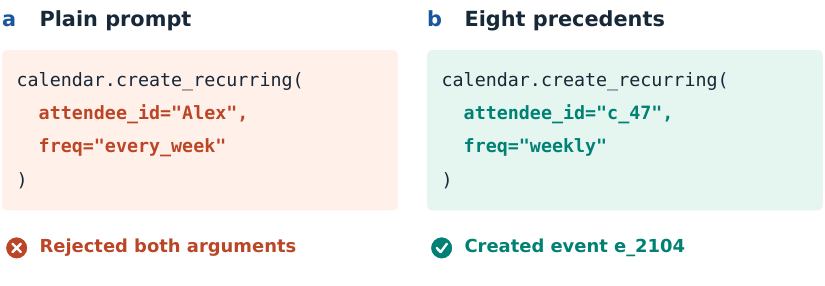}
\caption{\textbf{Prompt comparison.} The augmented prompt avoids the argument errors in F1 and F2.}
\label{fig:case_before_after}
\end{figure}

At a fixed checkpoint, greedy decoding with the retrieved block changes two arguments in the call (Figure~\ref{fig:case_before_after}). This paired example illustrates a training prompt. All benchmark scores use the plain evaluation context.

\end{document}